\documentclass{article} 
\usepackage{iclr2027_conference,times}
\usepackage{booktabs}
\usepackage{multirow}
\usepackage{graphicx}
\usepackage{subcaption}
\usepackage{algorithm}
\usepackage{algpseudocode}
\usepackage{wrapfig}
\usepackage{caption}
\usepackage{booktabs}
\usepackage{arydshln}

\usepackage{amsmath,amsfonts,bm}

\def\eqref#1{equation~\ref{#1}}

\def\1{\bm{1}}

\DeclareMathAlphabet{\mathsfit}{\encodingdefault}{\sfdefault}{m}{sl}
\SetMathAlphabet{\mathsfit}{bold}{\encodingdefault}{\sfdefault}{bx}{n}

\usepackage{hyperref}
\usepackage{url}

\title{COVE: Concept Vocabulary Evolution for Streaming Continual Visual Instruction Tuning}

\author{
Zixin Tong$^{1}$ \quad
Zhiqiang Gao$^{1,}$ \footnotemark[1] \quad
Yang Li$^{2,}$ \thanks{Corresponding authors.}  \\
$^{1}$International Frontier Interdisciplinary Research Institute, Wenzhou-Kean University, \\
$^{2}$School of Artificial Intelligence, The Chinese University of Hong Kong (Shenzhen), \\
\texttt{\{1338028, zgao\}@wku.edu.cn,
yangl@cuhk.edu.cn}\\
}

\iclrfinalcopy 
\begin{document}

\maketitle

\begin{abstract}
Continual Visual Instruction Tuning (CVIT) aims to enable multimodal large language models to continuously acquire new vision-language knowledge while retaining previously learned knowledge. Recent studies move toward more realistic streaming settings, where heterogeneous data arrive as interleaved and dynamically evolving distributions. In such streams, both the reuse of accumulated knowledge and the demand for additional adaptation capacity vary over time, making existing network expansion strategies difficult to match to varying adaptation demands. To address this challenge, we propose Concept Vocabulary Evolution (COVE), which organizes continual adaptation as an evolving vocabulary to accommodate varying adaptation demands. Specifically, COVE decomposes each incoming sample over the accumulated vocabulary, selectively refining reusable historical units when they sufficiently represent the sample, while reconstruction residuals drive the discovery of additional units when existing capacity becomes insufficient. Extensive experiments demonstrate that COVE improves continual performance and substantially reduces catastrophic forgetting, while further analyses show that the learned vocabulary dynamically evolves with the changing demands of the stream. Code is available at: \url{https://github.com/tongzixin716716/COVE}.


\end{abstract}

\section{Introduction}

Continual Visual Instruction Tuning (CVIT) aims to enable multimodal large language models (MLLMs) to continuously acquire new vision-language knowledge while retaining previously learned knowledge. Early CVIT methods~\cite{coin,smolora,lilora} often assume that data are organized into clearly separated tasks, while more recent task-free continual learning settings~\citep{taskfree,siburry} remove the need for explicit task identities and task boundaries. Moving further toward realistic deployment, Streaming Continual Visual Instruction Tuning (StrCVIT)~\cite{strlora} considers data arriving as a sequence of chunks, where each chunk may contain multiple interleaved task distributions and the composition of these distributions can vary over time.

Existing task-free approaches mainly address this setting through modular adaptation and network expansion strategies. Mixture-of-Experts (MoE) based \citep{coin,smolora} methods organize adaptation capacity by routing incoming data into multiple suitable experts without task identities. Network expansion methods \citep{pnn,expertgate,rcl} further increase model capacity to accommodate emerging adaptation requirements, introducing additional network components at predefined incremental stages. Dynamic expansion methods \citep{dmole,godmoe,cram,branchlora} further allow additional experts when the current model capacity becomes insufficient. These approaches improve the flexibility of continual adaptation without relying on explicit task identities. 

However, Streaming CVIT introduces an additional challenge beyond handling heterogeneous data within each chunk. The task distributions are interleaved in each chunk, as well as their relative proportions vary across the stream dynamically. Consequently, the knowledge required by each incoming chunk also changed over time. Both the extent to which incoming data can rely on previously learned knowledge, and the need for additional adaptation capacity may vary substantially across chunks. This creates a mismatch between the unpredicted adaptation demand of the data stream and the predefined structure used by existing modular methods, where a fixed expert pool only redistribute samples among existing experts and predefined expansion increase capacity at a fixed granularity. This raises a key challenge: how to automatically discover adaptation units from streaming data while leverage the growing accumulated knowledge to evolve them continually across data stream.

Based on this observation, we argue that continual adaptation should be guided by the relationship between incoming data and accumulated adaptation knowledge. If an incoming sample can be sufficiently represented by existing adaptation units, the relevant historical knowledge should be reused and selectively refined. If the existing units are insufficient, the remaining unexplained information should indicate the need for additional capacity. More importantly, the need of new capacity should also be determined from the current data rather than fixed in advance. In this way, the model can adjust both which adaptation units are used and how many units are maintained, allowing its adaptation structure suitable for the interleaved and dynamic streaming data.

To address this challenge, we propose Concept Vocabulary Evolution (COVE), which organizes continual adaptation as an evolving vocabulary of reusable units. Instead of prescribing a fixed adaptation structure, COVE first discovers adaptation units directly from the incoming data, allowing both the content and size of the vocabulary to be determined by the current adaptation demand. As new chunks arrive, COVE evaluates how the incoming data relate to the accumulated vocabulary, where knowledge that can be represented by existing units is reused and selectively refined, while insufficiently represented knowledge drives the discovery of additional units. Importantly, the number of newly introduced units is also determined from the current data rather than fixed in advance. In this way, COVE continually adjusts both the composition and the capacity of the adaptation vocabulary to the changing requirements of the stream. Extension experiments on streaming continual visual instruction tuning setting shows that our proposed method COVE achieves the state-of-the-art (SOTA) performance among existing methods and significantly mitigates catastrophic forgetting, with further analysis revealing how the vocabulary evolves throughout the dynamic data stream.
Our contributions are summarized as follows:
\begin{itemize}
    \item We identify a key challenge in streaming CVIT: as the composition of incoming data changes across chunks, the demand of reusable knowledge and newly required adaptation capacity also varies, making existing network expansion methods difficult to match to the the varying adaptation demands over time.
    \item We propose Concept Vocabulary Evolution (COVE), an evolving concept vocabulary framework that determines both the reuse of historical units and the introduction of new units from incoming data. COVE selectively refines reusable units and dynamically adjusts vocabulary size according to dynamical demands across data chunks.
    \item Extensive experiments on streaming CVIT benchmarks show that COVE improves overall continual performance while substantially reducing forgetting. Further analyses show that how the learned concept vocabulary dynamically evolves to fit the vary demand throughout the data stream.
\end{itemize}

\section{Related Work}

\paragraph{Continual Visual Instruction Tuning}

Continual Visual Instruction Tuning (CVIT) studies how multimodal large language models continually acquire new vision-language knowledge while retaining previously learned knowledge. Early studies \citep{cvit,coin,smolora} mainly formulate CVIT under a task-wise sequential protocol, where different tasks are presented to the model in separate stages. These settings generally assume a clear task-level organization, with each stage dominated by a predefined task. However, such clearly separated task stages are difficult to guarantee in realistic continual learning scenarios. Therefore, task-free continual learning \citep{taskfree,dcm,siburry,midblurry} relaxes the assumption of explicit task boundaries and task identities, allowing models to learn directly from non-stationary data streams. Building on this direction, StrLoRA \citep{strlora} introduces Streaming Continual Visual Instruction Tuning (StrCVIT) for MLLMs, where data arrive as a single-pass sequence of chunks and each chunk may contain a dynamically changing mixture of interleaved tasks. This setting change CVIT from task-organized sequential learning toward heterogeneous streaming adaptation. We consider this more realistic setting in our work. 

\paragraph{Modular Adaptation and Dynamic Expansion}

To mitigate interference between sequentially acquired knowledge, recent CVIT methods \citep{coin,clmoe,smolora,strlora} increasingly organize adaptation into multiple specialized modules. These approaches typically maintain a pool of parameter-efficient experts and selectively route incoming data to suitable modules. As continual learning scenarios evolve over time, fixed modular structures may constrained the model's flexibility for emerging adaptation demands. Therefore, dynamic expansion methods allow model expand capcity according to the incoming data, where VariGrow \citep{varigrow} introduces new experts when detecting distributional novelty, ProgLoRA \citep{proglora} progressively expands a LoRA pool, and GoD-MoE \citep{godmoe} determines whether additional experts are required based on existing model capabilities. Despite increasingly adaptive expansion strategies, the form and granularity of the expanded modules are generally predefined. Beyond expert routing and expansion, recent studies have also explored compositional adaptation through reusable bases and task-specific parameter updates to facilitate knowledge reuse across tasks \citep{moblora,core,dvbasi}. Instead, our COVE focuses on discovering adaptation modules from incoming data and evolving them along with the stream dynamically.



\section{Streaming Continual Visual Instruction Tuning}

Traditional continual visual instruction tuning (CVIT) typically assumes a task-wise learning protocol with explicit task boundaries, whose standard formulation is provided in Appendix~\ref{app:cvit}. In this work, we focus on the more realistic \textbf{Streaming Continual Visual Instruction Tuning (StrCVIT)} setting \citep{strlora}, where data arrive as a single-pass stream without explicit task identities or boundary information. Formally, the stream is represented as a sequence of data chunks $\mathcal{B}=\{\mathcal{B}_1,\mathcal{B}_2,\ldots,\mathcal{B}_n\}$, where each chunk $\mathcal{B}_t=\{(v_i^t,x_i^t,y_i^t)\}_{i=1}^{N_t}$ contains $N_t$ visual-instruction samples and may comprise multiple interleaved task distributions. The data distribution at time step $t$ can therefore be expressed as
\begin{equation}
    P_t=\sum_{m=1}^{M_t}\pi_t^{(m)}P^{(m)},
\end{equation}
where $M_t$ denotes the number of task distributions encountered up to time $t$, and $\pi_t^{(m)}\in[0,1]$ is the corresponding mixture weight satisfying $\sum_{m=1}^{M_t}\pi_t^{(m)}=1$. Both the participating distributions and their proportions may vary across chunks, resulting in an interleaved and dynamically evolving stream. At each step, the model adapts using only the current chunk and its retained model state, without access to ground-truth task identities or replaying samples from previous chunks, and the updated state is carried forward for continual adaptation throughout the stream.

\begin{figure}[t]
    \centering
    \includegraphics[width=1.0\linewidth]{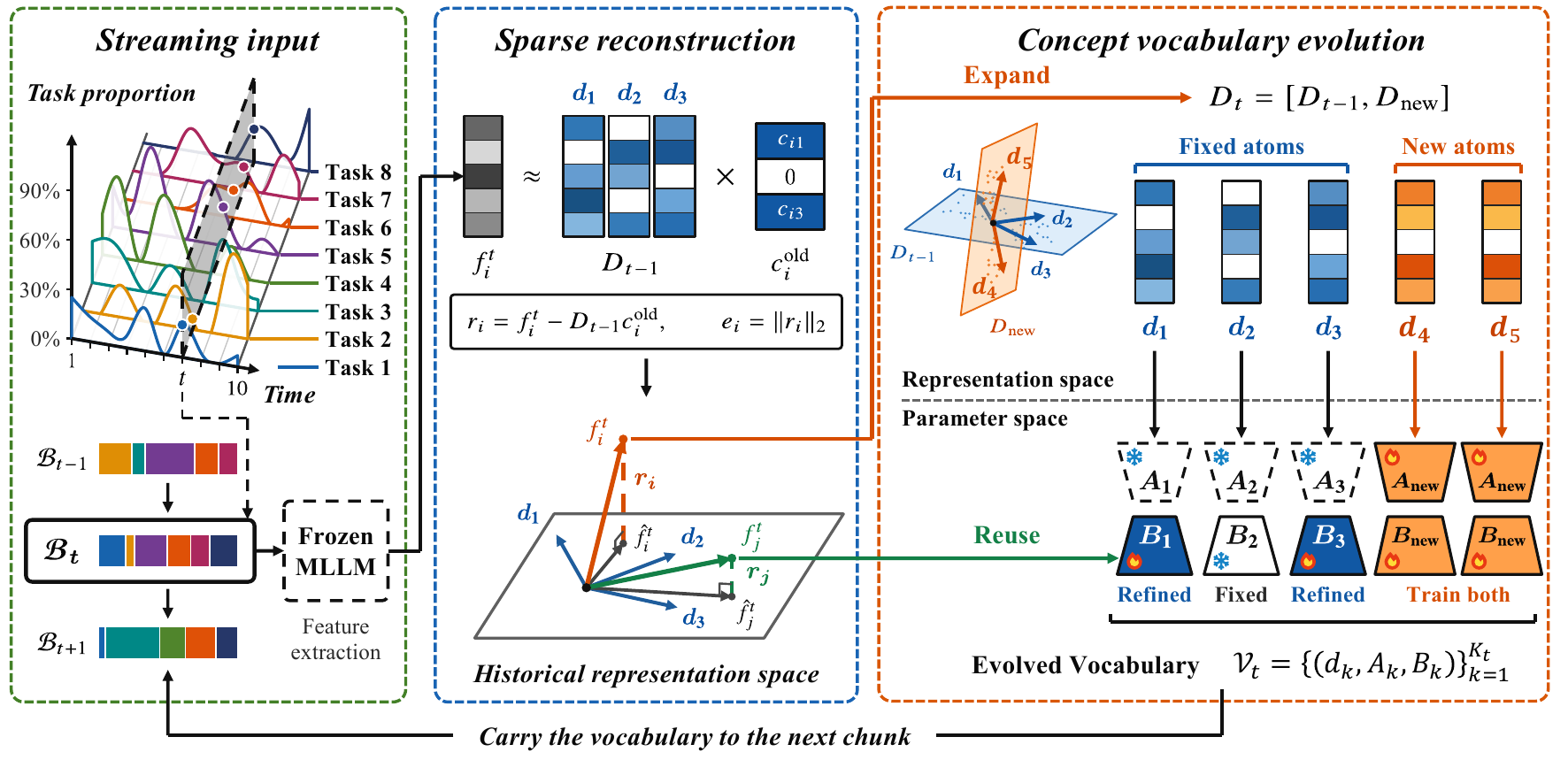}
    \caption{\textbf{Overview of Concept Vocabulary Evolution (COVE).} For each incoming data chunk, COVE sparsely decomposes sample features over the accumulated concept vocabulary. The reconstruction residual guides selective refinement of reusable historical units or data-driven expansion when existing units are insufficient. The evolved vocabulary is then carried forward for continual reuse and further evolution.}
    \label{fig:framework}
\end{figure}

\section{Proposed Method}



\vspace{-1mm}
\subsection{Framework Overview}

Fig.~\ref{fig:framework} illustrate the overall framework of \textbf{Concept Vocabulary Evolution (COVE)}. Our proposed COVE organizes continual adaptation as an evolving vocabulary of reusable adaptation units, allowing the adaptation structure to change together with the incoming data stream. Specifically, COVE maintains a dictionary
$D_t=[d_1,\ldots,d_{K_t}]$, where each atom $d_j$ represents an adaptation pattern discovered from streaming data. Each dictionary atom is associated with a LoRA expert $E_j$, which provides the corresponding parameter-efficient adaptation. Together, these atom--expert pairs form the concept vocabulary:
\begin{align}
    \mathcal{V}_t=\{(d_j,E_j)\}_{j=1}^{K_t},
\end{align}
where $K_t$ denotes the vocabulary size at time step $t$.

As illustrated in Fig.~\ref{fig:framework}, given an incoming data chunk $\mathcal{B}_t$ and the accumulated vocabulary $\mathcal{V}_{t-1}$, COVE first decomposes each sample feature over the historical dictionary $D_{t-1}$, which spans the historical representation space. The resulting sparse coefficients characterize which historical units can be reused for the current sample, while the reconstruction residual measures the information that cannot be sufficiently represented by the accumulated vocabulary. Based on these two signals, COVE evolves the vocabulary in a data-driven manner. Samples that can be adequately represented by existing units are used to selectively refine the corresponding historical experts, whereas samples with large residuals trigger the discovery of new dictionary atoms and their associated experts. Importantly, both the composition and the size of the vocabulary are determined from the incoming data rather than predefined in advance. The evolved vocabulary $\mathcal{V}_t$ is then carried forward to the next data chunk, allowing newly discovered units to become part of the accumulated knowledge and to be reused, refined, or further expanded as the stream evolves.

\subsection{Vocabulary Construction and Expansion}
\label{sec:vocabulary_con_exp}

We construct the initial vocabulary from the first data chunk $\mathcal{B}_1$. For each sample, we extract a question-conditioned multimodal feature $f_i^t=\phi_{\theta_0}(v_i^t,x_i^t)\in\mathbb R^d$, where $\phi_{\theta_0}$ denotes the feature extractor of the frozen pretrained MLLM, with the detailed feature construction provided in Appendix~\ref{sec:feature_extraction}. Given the feature matrix $F_1=[f_1^1,\ldots,f_{N_1}^1]$, we learn a candidate dictionary $\widetilde{D}_1$ through sparse dictionary learning:
\begin{align}
\min_{\widetilde{D}_1,\, C_1}
\frac{1}{2}\left\|F_1-\widetilde{D}_1 C_1\right\|_F^2
+\lambda_1\left\|C_1\right\|_1
+\lambda_g\sum_{j=1}^{K_1^{cand}}
\left\|C_{1,j:}\right\|_2,\quad
\text{s.t.} \left\| \tilde{d}_j\right\|_2=1.
\label{eq:init_dictionary}
\end{align}
The reconstruction term encourages the candidate atoms to represent the incoming data, while $\lambda_1$ and $\lambda_g$ control sample-level sparsity and atom-level selection, respectively. We retain candidate atoms with nonzero coefficient and instantiate a corresponding LoRA expert for each retained atom, forming the initial vocabulary $\mathcal{V}_1$.

For each subsequent data chunk $\mathcal{B}_t$ $(t>1)$, COVE first evaluates how well the historical vocabulary $\mathcal{V}_{t-1}$ can be used to represent the incoming samples. Specifically, we obtain the sparse coefficients of each sample over the historical dictionary $D_{t-1}$ by solving this objective below:
\begin{align}
c_i^{\mathrm{old}}
=
\arg\min_{c }
\frac{1}{2}
\left\|
f_i^t - D_{t-1}c
\right\|_2^2
+
\lambda_1 \|c\|_1.
\label{eq:old_sparse}
\end{align}
The resulting coefficients characterize the contribution of historical atoms to reconstruct each sample. Despite it can identify reusable units, it does not determine whether the existing vocabulary sufficiently represents the incoming data. We therefore measure the unexplained component through the reconstruction residual:
\begin{equation}
    r_i = f_i^t - D_{t-1}c_i^{\mathrm{old}},
    \qquad
    e_i = \|r_i\|_2.
    \label{eq:residual}
\end{equation}
Here, $e_i$  quantifies the extent of how much the historical dictionary cannot explain the incoming sample, providing a signal for discovering new adaptation units.

Based on this reconstruction residual, we identify whether the samples require additional adaptation units. Specifically, we introduce a threshold $\delta$ and define a reuse indicator $m_i = \mathbb{I}(e_i \leq \delta)$ to partition the incoming samples into a reuse set and a candidate discovery set:
\begin{align}
    \mathcal{R}_t = \{i : m_i = 1\}, \qquad
\mathcal{N}_t = \{i : m_i = 0\}.
\label{eq:reuse_partition}
\end{align}
Rather than expanding the vocabulary for each individual sample, we jointly handle the insufficiently represented samples to discover potentially reusable structures, reducing the influence of sample-specific noise. Given the selected sample features $F_t^{\mathrm{nov}}=[f_i^t]_{i\in\mathcal N_t}$, we learn candidate dictionary $\widetilde{D}_t$ while preserving the historical dictionary $D_{t-1}$. Specifically, we construct an expanded candidate dictionary $D_t^{\mathrm{cand}}=[D_{t-1},\widetilde D_t]$, where $\widetilde D_t$ contains $K_t^{\mathrm{cand}}$ candidate atoms. We formulate the joint learning objective as follows:
\begin{align}
\min_{\tilde{D}_t,\,C_t}\ \frac{1}{2}\left\|F_t^{\mathrm{nov}}-D_t^{cand}C_t\right\|_F^2+\lambda_1\left\|C_t\right\|_1+\lambda_g\sum_{j=1}^{k_t^{cand}} \left\| \widetilde{C}_{t,j:} \right\|_2,\quad \text{s.t.}\ D_{t-1}^{\top}\widetilde{D}_t=0,\quad
\left\| \tilde{d}_j\right\|_2=1.
\label{eq:expansion}
\end{align}
Here, $\widetilde{C}_t$ denotes the coefficient associated with the candidate atoms. The reconstruction term allows historical and candidate atoms to jointly represent the selected samples, while the orthogonality constraint aims to reduce overlap with previously learned atoms. The group sparsity term encourages atom-level selection, allowing redundant candidates to be discarded. We retain candidate atoms with nonzero coefficient and associate each retained atom with a newly instantiated LoRA expert, thereby expanding the vocabulary to $\mathcal{V}_t$. If no candidate atoms are retained, the vocabulary retain unchanged.


\subsection{Expert Composition and Adaptation}
\label{sec:adaptation}
Following the structural update of the vocabulary, we recompute the sparse coefficients of each incoming sample over the updated dictionary $D_t$:
\begin{align}
    c_i=\arg\min_{c}\frac{1}{2}\left\|f_i^t-D_tc\right\|_2^2+\lambda_1\|c\|_1.
    \label{eq:new_sparse_coef}
\end{align}
The resulting sparse coefficients determine the sample-specific composition of adaptation units. And each dictionary atom is associated with a cross-layer LoRA expert $E_j=\{A_j^{(\ell)},B_j^{(\ell)}\}_{\ell=1}^{L}$. Using the same coefficient $c_{ij}$ across adapted layers, the sample-specific computation at layer $\ell$ is given by
\begin{align}
y_i^{(\ell)}=W_0^{(\ell)}x_i^{(\ell)}+b^{(\ell)}+s\sum_{j=1}^{K_t}c_{ij}B_j^{(\ell)}A_j^{(\ell)}x_i^{(\ell)},
\label{eq:expert_composition}
\end{align}
where $s$ denotes the LoRA scaling factor. In this way, each incoming sample combines historical and newly introduced adaptation units according to its sparse coefficients.

Having established the sample-specific composition, we next consider how to adapt these experts using incoming data. We still apply the standard supervised fine-tuning (SFT) objective to optimize the model:
\begin{equation}
\mathcal{L}_{\mathrm{SFT}}
=
-\sum_i
\log p_{\theta}
\left(
y_i^t \mid v_i^t,x_i^t
\right).
\label{eq:sft_objective}
\end{equation}
However, COVE adopts different adaptation strategies for newly introduced and historical experts, because the reuse and novel samples identified in Section~\ref{sec:vocabulary_con_exp} provide different signals for expert adaptation. Novel samples are insufficiently represented by the historical vocabulary and therefore guide the learning of newly introduced experts. In contrast, reuse samples can be represented by existing units and are used to further refine historical experts.
Therefore, for each newly introduced expert $j>K_{t-1}$, both LoRA matrices $A_j^{(\ell)}$ and $B_j^{(\ell)}$ are trained exclusively on samples from $\mathcal{N}_t$. Accordingly, for historical experts $j\leq K_{t-1}$, we freeze $A_j^{(\ell)}$ to preserve its learned input projection and selectively update $B_j^{(\ell)}$ using samples from the reuse set $\mathcal R_t$. 

Since multiple historical experts may contribute to the same reuse sample, we further control their adaptation strengths according to their relative contributions in the sparse composition. Specifically, we define the responsibility of expert $j$ for sample $i$ as:
\begin{equation}
\rho_{ij}
=
\frac{|c_{ij}|}
{\sum_{k=1}^{K_t}|c_{ik}|+\epsilon},
\label{eq:responsibility}
\end{equation}
where $c_{ij}$ denotes the sparse coefficient in Eq.~\ref{eq:new_sparse_coef}. We then use this responsibility to modulate the updates of historical experts. For each $j\leq K_{t-1}$, the gradients of historical experts are weighted as
\begin{align}
    \nabla_{B_j^{(\ell)}}\mathcal L_i
\leftarrow
\rho_{ij}\nabla_{B_j^{(\ell)}}\mathcal L_i, \quad \nabla_{A_j^{(\ell)}}\mathcal{L}_i=0,
\qquad \text{where} \quad i\in\mathcal R_t,
\label{eq:gradient}
\end{align}
where $\mathcal L_i$ denotes the SFT loss for sample $i$. In this way, historical experts are selectively refined according to their responsibilities for reusable samples.

After adaptation, the vocabulary incorporates newly learned experts and selectively refined historical experts. The evolved vocabulary $\mathcal{V}_t$ is then carried forward to the next data chunk, where newly introduced units become part of the historical vocabulary and can be reused, refined, or further expanded upon as the data stream evolves. The algorithm of our method is shown in the Algorithm~\ref{alg:cove}

\begin{table*}[t]
\centering
\caption{
Comparison of continual learning methods on streaming benchmarks with
InternVL3.5-4B-Pretrained and InternVL3.5-8B-Pretrained as the base models.
Higher AP/MAP/Final AP ($\uparrow$) and lower AF/MAF ($\downarrow$)
indicate better performance.
}
\label{tab:main_results}
\resizebox{\textwidth}{!}{%
\begin{tabular}{lccccccccccccccccccc}
\toprule
\multirow{2}{*}{Method}
& \multicolumn{2}{c}{VQAv2}
& \multicolumn{2}{c}{Grounding}
& \multicolumn{2}{c}{TextVQA}
& \multicolumn{2}{c}{ImageNet-R}
& \multicolumn{2}{c}{Flickr30k}
& \multicolumn{2}{c}{ChartQA}
& \multicolumn{2}{c}{IconQA}
& \multicolumn{2}{c}{CLEVR}
& \multicolumn{2}{c}{Overall}
& \multirow{2}{*}{Final AP$\uparrow$}
\\
\cmidrule(lr){2-3}
\cmidrule(lr){4-5}
\cmidrule(lr){6-7}
\cmidrule(lr){8-9}
\cmidrule(lr){10-11}
\cmidrule(lr){12-13}
\cmidrule(lr){14-15}
\cmidrule(lr){16-17}
\cmidrule(lr){18-19}
& AP$\uparrow$ & AF$\downarrow$
& AP$\uparrow$ & AF$\downarrow$
& AP$\uparrow$ & AF$\downarrow$
& AP$\uparrow$ & AF$\downarrow$
& AP$\uparrow$ & AF$\downarrow$
& AP$\uparrow$ & AF$\downarrow$
& AP$\uparrow$ & AF$\downarrow$
& AP$\uparrow$ & AF$\downarrow$
& MAP$\uparrow$ & MAF$\downarrow$
& \\
\midrule

\multicolumn{20}{l}{\textbf{InternVL3.5-4B-Pretrained}} \\
\midrule

Zero-shot
& 69.00 & --
& 52.60 & --
& 20.13 & --
& 25.80 & --
& 6.29 & --
& 53.60 & --
& 64.40 & --
& 85.80 & --
& 47.20 & --
& -- \\

Joint LoRA
& 70.20 & --
& 64.00 & --
& 74.87 & --
& 37.00 & --
& 7.27 & --
& 85.20 & --
& 70.80 & --
& 84.60 & --
& 61.74 & --
& -- \\

Sequential-LoRA
& 69.92 & 2.07
& 59.68 & 2.28
& 74.33 & 1.63
& 35.20 & 6.67
& 6.87 & 4.12
& 83.66 & 0.89
& 64.94 & 3.07
& 77.48 & 17.02
& 59.01 & 4.72
& 59.66 \\

MoELoRA
& 69.30 & 1.86
& 57.10 & 3.05
& 70.72 & 1.12
& 36.54 & 1.36
& 6.84 & 2.70
& 81.14 & \textbf{0.07}
& 68.20 & 2.29
& 85.74 & 5.70
& 59.45 & 2.27
& 61.94 \\

VariGrow
& 69.00 & 3.25
& 63.68 & 4.08
& \textbf{76.93} & 0.91
& 36.74 & 6.81
& 5.86 & 16.36
& \textbf{83.84} & 0.99
& 71.78 & 2.01
& 69.74 & 22.51
& 59.70 & 7.12
& 61.96 \\

SMoLoRA
& 70.00 & 1.79
& 52.12 & 7.95
& 70.67 & 0.66
& 35.64 & 2.98
& 6.59 & 2.86
& 75.88 & 1.66
& 68.52 & 1.72
& 78.00 & 13.38
& 57.18 & 4.12
& 61.97 \\

StrLoRA
& \textbf{71.26} & 0.70
& 64.34 & 0.64
& 74.17 & 0.28
& 37.08 & 6.89
& 7.16 & 5.55
& 79.42 & 0.21
& \textbf{74.88} & \textbf{0.26}
& 88.88 & 4.61
& 62.15 & 2.39
& 63.94 \\

\textbf{COVE (Ours)}
& 71.18 & \textbf{0.36}
& \textbf{64.76} & \textbf{0.09}
& 76.85 & \textbf{0.11}
& \textbf{41.46} & \textbf{1.26}
& \textbf{7.33} & \textbf{1.84}
& 83.14 & 0.72
& 74.70 & 0.31
& \textbf{91.52} & \textbf{0.55}
& \textbf{63.87} & \textbf{0.66}
& \textbf{65.57} \\

\midrule
\multicolumn{20}{l}{\textbf{InternVL3.5-8B-Pretrained}} \\
\midrule

Zero-shot
& 69.40 & --
& 34.60 & --
& 13.00 & --
& 29.40 & --
& 6.72 & --
& 65.80 & --
& 65.20 & --
& 94.00 & --
& 47.27 & --
& -- \\

Joint LoRA
& 71.20 & --
&64.80 & --
& 77.87 & --
& 43.00 & --
& 7.02 & --
& 85.20 & --
& 75.60 & --
& 84.60 & --
& 63.66 & --
& -- \\

Sequential-LoRA
& 70.40 & 2.19
& 57.94 & 3.08
& 78.00 & 1.96
& 37.12 & 7.06
& 7.26 & 4.77
& \textbf{86.66} & 0.88
& 66.39 & 4.02
& 80.16 & 18.02
& 60.49 & 5.25
& 61.07\\

MoELoRA
& 70.54 & 1.67
& 56.29 & 2.61
& 75.30 & 1.20
& 38.30 & \textbf{1.78}
& 7.30 & 2.70
& 85.08 & \textbf{0.05}
& 70.56 & 2.26
& 88.54 & 6.76
& 61.49 & 2.38
& 63.70\\

VariGrow
& 70.04 & \textbf{0.34}
& 55.56 & 4.51
& 78.72 & 3.84
& 38.88 & 2.12
& 5.93 & 15.26
& 85.24 & 0.88
& 73.00 & 1.59
& 87.76 & 8.58
& 61.89 & 4.64
& 62.84\\

SMoLoRA
& 70.83 & 1.76
& 49.88 & 8.00
& 74.32 & 0.75
& 36.98 & 3.48
& 6.90 & 2.32
& 79.46 & 1.33
& 71.01 & 1.85
& 81.16 & 13.43
& 58.82 & 4.12
& 63.07\\

StrLoRA
& 71.82 & 0.72
& \textbf{61.69} & 0.50
& 77.04 & 0.37
& 39.14 & 6.64
& 7.51 & 5.36
& 84.18 & 0.08
& 76.95 & \textbf{0.49}
& 92.28 & 4.74
& 63.83 & 2.36
& 65.42\\

\textbf{COVE (Ours)}
& \textbf{71.96} & 0.47
& 58.48 & \textbf{0.27}
& \textbf{80.85} & \textbf{0.33}
& \textbf{41.80} & 2.59
& \textbf{7.56} & \textbf{0.96}
& 84.96 & 0.16
& \textbf{77.08} & 0.65
& \textbf{95.12} & \textbf{1.08}
& \textbf{64.73} & \textbf{0.81}
& \textbf{66.38}\\

\bottomrule
\end{tabular}%
}
\end{table*}

\section{Experiments}
In this section, we evaluate our proposed COVE on Streaming CVIT setting, and we primarily evaluate COVE on InternVL3.5-4B-Pretrained and InternVL3.5-8B-Pretrained, and further verify its generality on Gemma3-4B-PT. More Implementation Details are shown in Appendix~\ref{app:implementation_details}.

\subsection{Experimental Setup}

\paragraph{Evaluation Protocol.}

We follow the streaming continual visual instruction tuning setting introduced by StrCVIT, but independently construct all streaming benchmarks according to its stream-generation protocol rather than using the original benchmark data. All compared methods are reimplemented and evaluated on exactly the same constructed streams for controlled comparison.

\paragraph{Streaming Data Construction.} Following the Streaming Continual Visual Instruction Tuning (StrCVIT)\citep{strlora} setting, we construct heterogeneous data streams from a collection of vision-language datasets,  including VQAv2\citep{vqav2}, Grounding\citep{grounding}, TextVQA\citep{textvqa}, ImageNet-R\citep{imagenetr}, Flickr30k\citep{flickr30k}, ChartQA\citep{chartqa}, IconQA\citep{iconqa}, CLEVR\citep{clevr}, GQA\citep{gqa}, Place365\citep{places365}, RSVQA-HR\citep{rsvqa}, OCRVQA\citep{ocrvqa} and TextCaps\citep{textcaps}. At each time step $t$, samples from multiple datasets are mixed within the same data chunk, and both the participating distributions and their proportions vary across chunks. We construct three benchmark variants containing 8, 10, and 13 datasets, respectively. The complete stream compositions and construction details are provided in Appendix~\ref{app:stream_composition}. Also, we independently construct streaming data sequences with 10, 15, and 20 chunks to evaluate the robustness of COVE under different stream configurations.

\paragraph{Evaluation Metrics.}
Following the evaluation protocol of StrCVIT~\citep{strlora}, we evaluate continual learning performance using Average Performance (AP), Average Forgetting (AF), Mean Average Performance (MAP), and Mean Average Forgetting (MAF). Specifically, AP and AF measure the performance and forgetting of each dataset throughout the stream, while MAP and MAF report their averages across all datasets. 
Higher AP/MAP and lower AF/MAF indicate better continual learning performance. We additionally report Final AP, defined as the mean task accuracy of the final data chunk. Detailed metric definitions are provided in Appendix~\ref{app:metrics}.

\paragraph{Compared Methods.}
We compare COVE with five representative baselines. First, \textbf{Zero-shot} evaluates the pretrained model without any adaptation. \textbf{Joint LoRA}\citep{lora} jointly trains a single LoRA module using all stream data and is included as an offline reference rather than a continual-learning method, while \textbf{Sequential-LoRA} continuously fine-tunes a single shared LoRA module on incoming data chunks. As for expert-based CVIT method,  \textbf{MoELoRA}\citep{coin} employs a mixture of LoRA experts for continual adaptation, whereas \textbf{SMoLoRA}\citep{smolora} introduces separate routing mechanisms for visual understanding and instruction following. \textbf{VariGrow}\citep{varigrow} dynamically expands the model capacity based on novelty detection in task-agnostic continual learning. Finally, \textbf{StrLoRA}\citep{strlora} is specifically designed for streaming continual visual instruction tuning, employing hierarchical expert routing and routing-stability regularization to handle dynamically evolving data streams. Appendix~\ref{app:baseline} give more details of these baselines.

\subsection{Main Results}
\begin{figure}[t]
    \centering

    \begin{subfigure}[t]{0.43\linewidth}
        \centering
        \includegraphics[width=\linewidth]{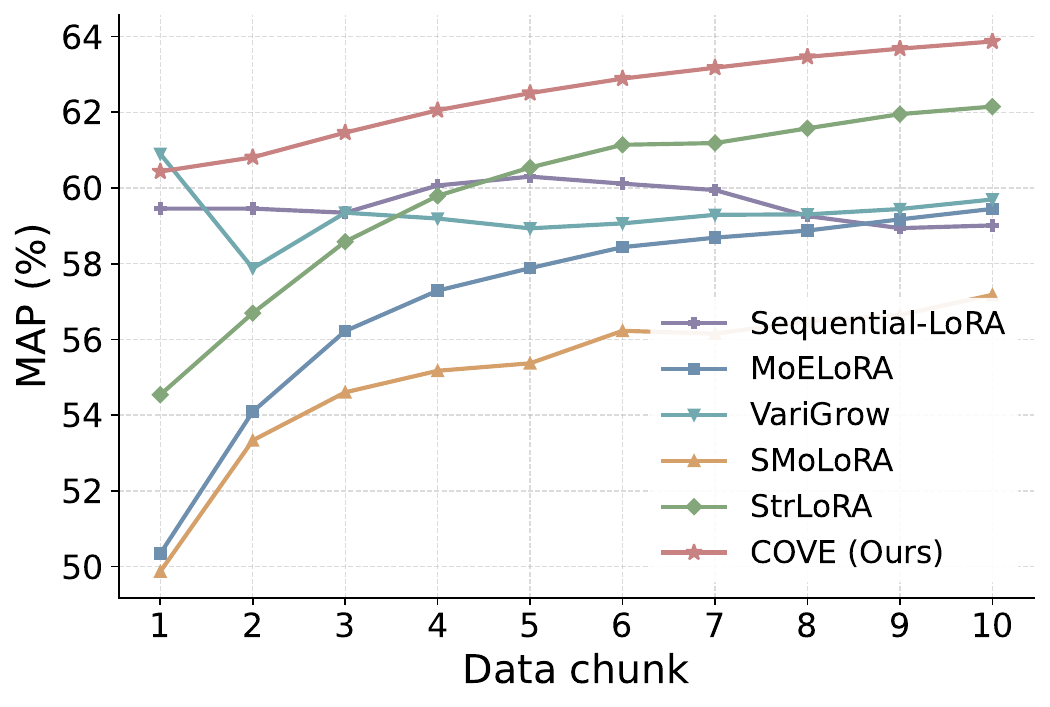}
        \caption{Mean Average Performance.}
        \label{fig:map}
    \end{subfigure}
    \hspace{0.02\linewidth}
    \begin{subfigure}[t]{0.43\linewidth}
        \centering
        \includegraphics[width=\linewidth]{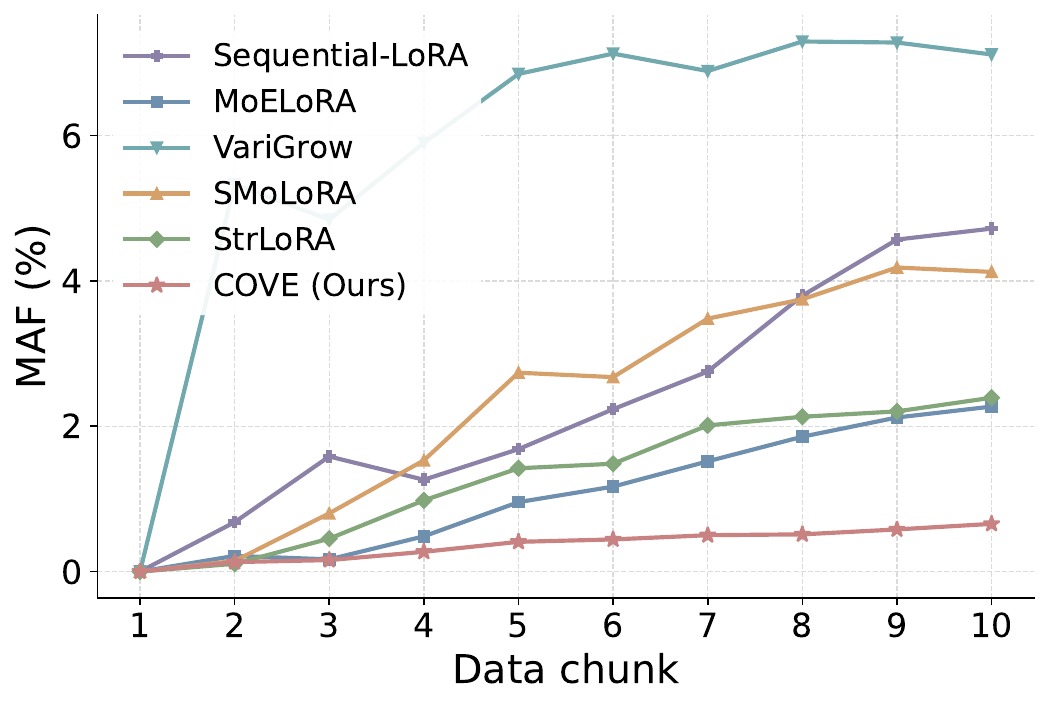}
        \caption{Mean Average Forgetting.}
        \label{fig:maf}
    \end{subfigure}

    \caption{Performance evolution over the streaming process.}
    \label{fig:map_maf}
\end{figure}
We evaluate COVE under dynamically evolving streaming data and compare it with representative continual adaptation methods across different model scales. As shown in Table~\ref{tab:main_results}, COVE obtain the highest MAP and Final AP and the lowest MAF among the compared methods. On InternVL3.5-4B-Pretrained, COVE obtains 63.87 MAP and 0.66 MAF, compared with 62.15 MAP and 2.39 MAF for StrLoRA. COVE also achieves the highest Final AP of 65.57, indicating that its advantage is maintained at the end of the stream. A similar trend is observed on InternVL3.5-8B-Pretrained, where COVE reaches 64.73 MAP, 0.81 MAF, and 66.38 Final AP, consistently outperforming the compared continual adaptation methods in overall and final-stage performance.

At the dataset level, COVE also demonstrates strong performance across heterogeneous vision-language distributions. On InternVL3.5-4B, COVE achieves 41.46 AP on ImageNet-R and 91.52 AP on CLEVR, improving over StrLoRA by 4.38 and 2.64 points, respectively. Meanwhile, it substantially reduces forgetting on several datasets, with AF values of only 0.09 on Grounding, 0.11 on TextVQA, and 0.55 on CLEVR. Similar behavior can be observed on InternVL3.5-8B, where COVE achieves strong AP on TextVQA, ImageNet-R, and CLEVR while maintaining low forgetting on multiple datasets such as Grounding, Flickr30k, and ChartQA. Although the best result on individual datasets may vary across methods, the improvements of COVE are distributed across different types of visual understanding and reasoning tasks rather than being dominated by a single dataset.

Fig.~\ref{fig:map_maf} further illustrates the performance evolution throughout the stream. COVE maintains a consistently strong MAP trajectory as new data chunks arrive, while its MAF remains low throughout the continual adaptation process. In contrast, several compared methods accumulate increasingly pronounced forgetting in later stages of the stream. These results suggest that evolving the adaptation structure together with the incoming stream allows COVE to better accommodate changing adaptation demands while preserving previously acquired knowledge.

Additional experiments in Appendix~\ref{app:additional_exp} further evaluate COVE under different stream configurations, benchmark scales, and model architectures, providing additional evidence of its effectiveness under diverse and dynamically evolving streaming settings.

\begin{figure*}[t]
    \centering
    \begin{subfigure}[t]{0.55\textwidth}
        \centering
        \includegraphics[width=\linewidth]{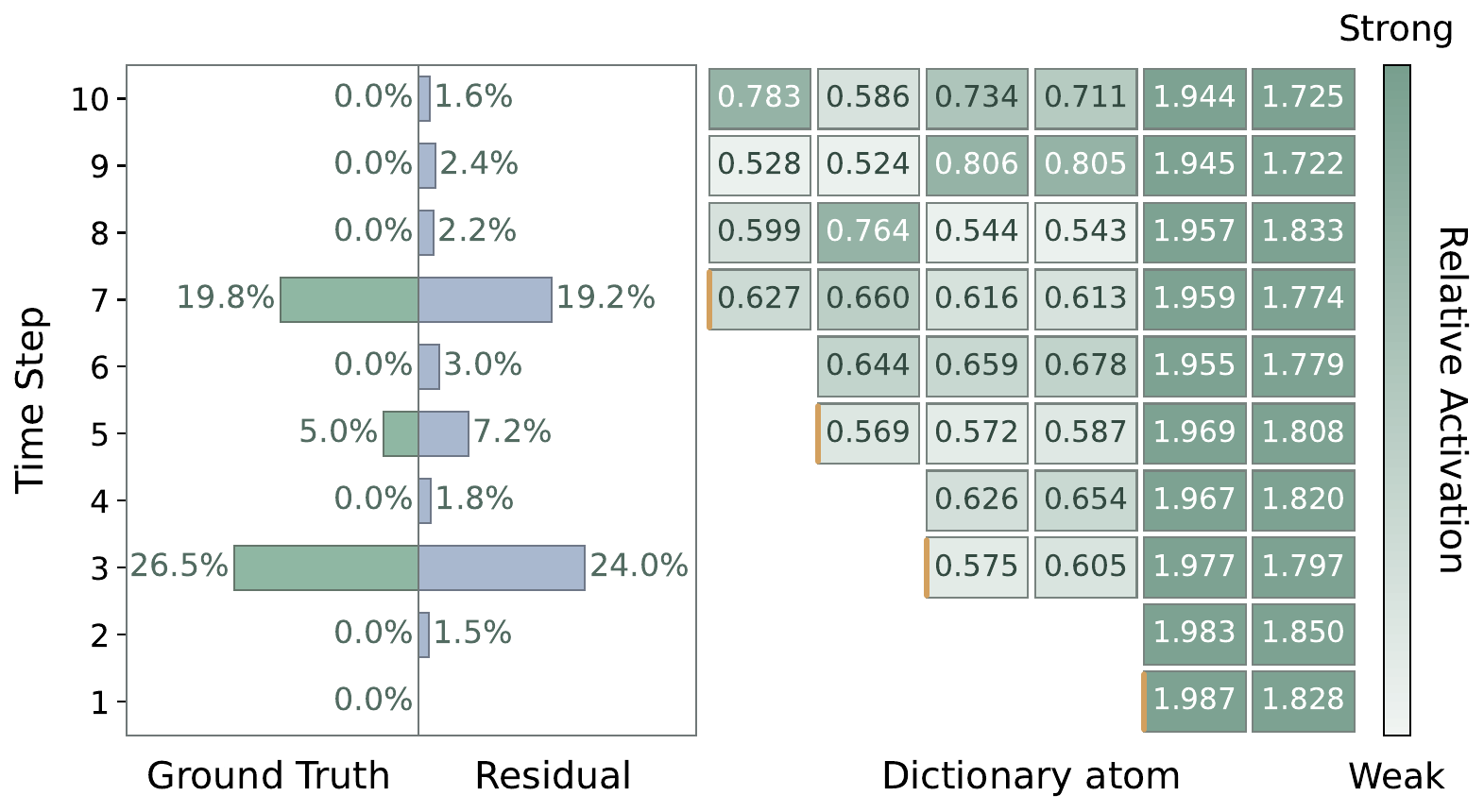}
        \caption{Adaptation-demand alignment.}
        \label{fig:expansion_behavior}
    \end{subfigure}
    \hfill
    \begin{subfigure}[t]{0.4\textwidth}
        \centering
        \includegraphics[width=\linewidth]{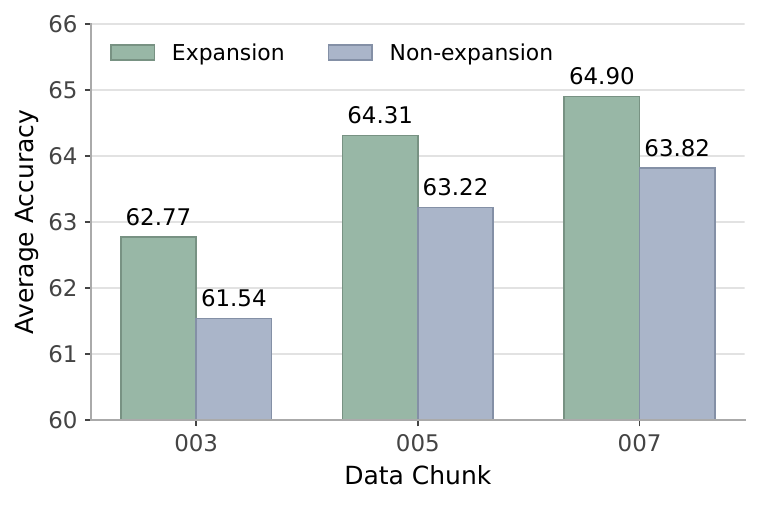}
        \caption{Effect of vocabulary expansion.}
        \label{fig:expansion_acc}
    \end{subfigure}

    \caption{Analysis of vocabulary evolution in COVE: 
(a) adaptation-demand alignment through residual-guided expansion and dictionary activation; 
(b) performance of expansion samples before and after vocabulary evolution.}
    \label{fig:expansion_analysis}
\end{figure*}
\vspace{-2pt}

\subsection{Analysis of Vocabulary Evolution}

\paragraph{Adaptation-Demand Alignment.}
We first examine whether the evolution of the learned concept vocabulary follows the changing adaptation demands of the streaming data. As shown in Fig.~\ref{fig:expansion_analysis}(a), the proportion of samples identified as insufficiently represented by the historical vocabulary exhibits a trend consistent with the ground-truth emergence of novel distributions. This indicates that the reconstruction residual provides a meaningful signal of when the accumulated vocabulary becomes insufficient for the incoming data. Correspondingly, vocabulary expansion is triggered when such unexplained demand emerges, while the vocabulary remains unchanged when the historical units are sufficient to represent the incoming chunk. The resulting expert growth across expansion stages is reflected in Fig.~\ref{fig:expansion_analysis}(a), which illustrates how new dictionary atoms are introduced as adaptation demands emerge.

The activation map further reveals the complementary reuse behavior of the vocabulary. Atoms discovered in early chunks remain active across later stages, showing that previously accumulated units continue to provide reusable adaptation knowledge. Meanwhile, units introduced during later expansion stages can also be reactivated by subsequent chunks, indicating that newly discovered knowledge is incorporated into the historical vocabulary and becomes reusable as the stream evolves. Together, these observations show that COVE dynamically adjusts both the reuse and expansion of adaptation units according to the changing demands of the stream.

\paragraph{Functional Effect of Vocabulary Evolution.}
We further examine whether the newly introduced units provide useful adaptation capacity for samples that are insufficiently represented by the historical vocabulary. For each chunk that triggers vocabulary expansion, we evaluate held-out samples per task before and after incorporating the newly discovered units. As shown in Fig.~\ref{fig:expansion_analysis}(b), the evolved vocabulary consistently improves the average accuracy on these samples compared with using the historical vocabulary alone. This indicates that the expansion is not merely a structural change in vocabulary size, the newly introduced units capture adaptation demands that cannot be sufficiently handled by the accumulated historical units. Hence the residual-guided expansion provides functional capacity precisely when the existing vocabulary becomes insufficient for the incoming data.

\begin{wrapfigure}{r}{0.45\textwidth}
    \vspace{-8pt}
    \centering
    \includegraphics[width=\linewidth]{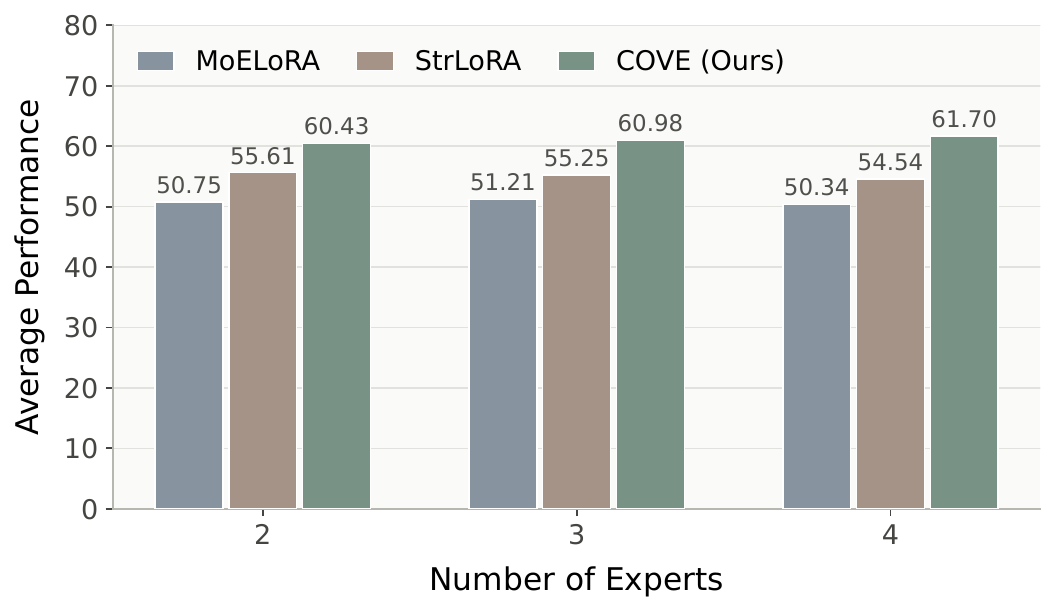}
    \caption{Performance comparison under different expert budgets.}
    \label{fig:expert_count}
    \vspace{-15pt}
\end{wrapfigure}

\paragraph{Data-Driven Vocabulary Construction.}
We further examine whether constructing the adaptation vocabulary directly from incoming data leads to more effective adaptation units than using predefined expert structures. To isolate the effect of vocabulary construction from subsequent vocabulary expansion and historical-unit refinement, we conduct this analysis on the first data chunk. We vary the dictionary regularization coefficients to obtain vocabularies with different numbers of retained units and compare COVE with MoELoRA and StrLoRA under matched expert budgets.

As shown in Fig.~\ref{fig:expert_count}, COVE consistently achieves stronger average performance across different vocabulary sizes. Notably, COVE with only two retained units already outperforms both MoELoRA and StrLoRA using four experts. This indicates that the advantage of COVE does not simply arise from maintaining more adaptation capacity. Instead, discovering adaptation units directly from the incoming data yields a more effective vocabulary, allowing the available capacity to better capture the adaptation requirements of the current data.

\subsection{Ablation Study and Parameter Budget Comparison}







\begin{wraptable}[6]{r}{0.46\textwidth}
\vspace{-15pt}
\centering

\caption{Ablation study.}
\label{tab:ablation}

\vspace{-10pt}
\scriptsize
\setlength{\tabcolsep}{2.5pt}

\begin{tabular}{lccccc}
\toprule
\textbf{Setting}
& \textbf{Ref.}
& \textbf{Exp.}
& \textbf{$\rho$}
& \textbf{MAP$\uparrow$}
& \textbf{MAF$\downarrow$} \\
\midrule

\textbf{COVE}
& $\checkmark$
& $\checkmark$
& $\checkmark$
& \textbf{63.87}
& \textbf{0.66} \\

w/o $\rho$
& $\checkmark$
& $\checkmark$
&
& 63.77
& 0.70 \\

w/o refinement
&
& $\checkmark$
&
& 63.67
& 1.87 \\

w/o expansion
& $\checkmark$
&
& $\checkmark$
& 63.84
& 1.99 \\

\bottomrule
\end{tabular}

\vspace{-6pt}
\end{wraptable}
\textbf{Ablation Study.} We ablate the major components of COVE to examine their contributions to continual adaptation. As shown in Table~\ref{tab:ablation}, removing vocabulary expansion increases MAF from 0.66 to 1.99, despite only minor changes in MAP. While disabling historical-expert refinement raises it to 1.87, with its MAP also decreases heavily. This indicates that both adaptive expansion and selective refinement play important roles in preserving previously acquired knowledge throughout the stream. Removing the responsibility-based gradient scaling $\rho$ leads to a smaller degradation, with MAF increasing from 0.66 to 0.70, suggesting that $\rho$ provides an additional fine-grained control over historical expert updates. Overall, COVE achieves the best balance between continual performance and forgetting.

\begin{table}[t]
\centering
\small
\setlength{\tabcolsep}{6pt}
\renewcommand{\arraystretch}{1.15}
\caption{Comparison of parameter and computational costs.}
\label{tab:parameter_budget}
\begin{tabular}{lccc}
\hline
Method & Avg. Trainable Params. (M) 
& Final Total Params. (M) 
& Avg. Time/Chunk (s) \\
\hline
MoELoRA & 53.91 & 4769.35 & 2951.66 \\
StrLoRA & 96.02 & 4977.32 & 3846.93 \\
\textbf{COVE} & 22.65 & 4782.07 & 3444.96 \\
\hline
\end{tabular}
\end{table}

\textbf{Parameter Budget Comparison.} We further compare COVE with MoELoRA and StrLoRA in terms of parameter and computational costs, as reported in Table~\ref{tab:parameter_budget}. Trainable parameters are counted according to each method's original implementation, including all parameters enabled for training at each stage. COVE requires substantially fewer average trainable parameters (22.65M) than MoELoRA (53.91M) and StrLoRA (96.02M), while maintaining a comparable final model size. In particular, COVE has a smaller final model size than StrLoRA. This is partly attributed to its sparse-coefficient-based expert selection, which avoids the additional sample router and EMA teacher parameters used by StrLoRA. Although COVE introduces a modest runtime overhead over MoELoRA due to online dictionary learning, it remains faster than StrLoRA. These results demonstrate that COVE achieves better continual learning performance without relying on a larger model or a greater trainable parameter budget.

\section{Limitations and Future Work}
COVE currently evolves the concept vocabulary mainly through selective refinement and vocabulary expansion. While the experts associated with historical units can be refined, the dictionary structure itself follows an incremental-only evolution: existing atoms are retained, and newly discovered atoms are added without explicitly reorganizing, merging, or replacing previous ones. Over long-term streams, this may lead to redundant units or make the accumulated vocabulary less representative under gradual concept drift. A promising direction is therefore to develop reliable vocabulary restructuring mechanisms, such as consolidation, merging, or carefully controlled atom updates, while avoiding unstable changes caused by transient streaming data.

\section{Conclusion}
In this work, we proposed Concept Vocabulary Evolution (COVE) for streaming continual visual instruction tuning, which organizes continual adaptation as an evolving vocabulary of reusable adaptation units. COVE discover adaptation unit form incoming data, expands the vocabulary when existing units are insufficient to capture emerging adaptation demands and then selectively refines reusable historical units. Extensive experiments demonstrate that COVE achieves strong continual performance with substantially reduced forgetting across evolving data streams.

\section*{Acknowledgments}
This work is supported in part by the Natural Science Foundation of China (Grant 62371270), 
the Zhejiang Provincial Natural Science Foundation – Exploration Project under No. LMS26F020007,
the Wenzhou Applied Fundamental Research Program (Basic Research) under No. GG20250198,
the WKU 2026 International Frontier Interdisciplinary Research Institute Talent Program under No. WKUTP2026002.
We thank Zihui Zhao for his contributions to the
preliminary exploration of this research.



\section*{AI use statement}
Generative AI tools were used solely to assist with code checking and language polishing. All AI-assisted work was reviewed and verified by the authors. The authors take full responsibility for the final content of this work.

\section*{Reproducibility statement}

For reproducibility, Sections~\ref{sec:vocabulary_con_exp} and \ref{sec:adaptation} describe the core formulation of COVE, while Algorithm~\ref{alg:cove} summarizes the complete continual adaptation workflow. Abstract provides the code implementation of the core vocabulary evolution algorithm. and Appendix~\ref{app:implementation_details} further introduce the  detailed implementation and training configurations, including optimization, LoRA settings, dictionary learning, hyperparameters, and hardware. The streaming benchmark construction and evaluation metrics are documented in Appendices~\ref{app:stream_composition} and \ref{app:metrics}, respectively. Together, these materials provide the information necessary to reproduce the training, evaluation, and analysis of COVE.

\clearpage
\bibliography{iclr2027_conference}
\bibliographystyle{iclr2027_conference}

\clearpage
\appendix

\section{Continual Visual Instruction Tuning}
\label{app:cvit}
Continual Visual Instruction Tuning (CVIT)\citep{coin,survey} aims to adapt a pretrained MLLMs to a sequential visual-instruction tasks while preserving the knowledge acquired from previous stages. Let $T = \{T_1, T_2, \ldots, T_n\}$ denotes a series of tasks, and $D = \{D_1, D_2, \ldots, D_n\}$ represents the corresponding instruction datasets. At each time step $t$, the model receives a new training set $\mathcal{D}_t = \{(v_i^t, x_i^t, y_i^t)\}_{i=1}^{N_t}$, consisting of the visual input $v_i^t$, the textual instruction $x_i^t$, and the response $y_i^t$. Meanwhile, the model integrates new knowledge and mitigates forgetting prior tasks, which previously data $\{D_i\}_{i=1}^{t-1}$ is generally unavailable except the replay-based method. The key challenge of CVIT is fine-tuning for new tasks with complex multimodal data while generalizing across past tasks to avoid catastrophic forgetting. Furthermore, because of the high computational cost of repeatedly fine-tuning MLLMs, existing works\citep{coin,lora,strlora} adopted parameter-efficient fine-tuning (PEFT) to reduce the number of trainable parameters. In particular, Low-Rank Adaptation (LoRA) updates a pretrained weight matrix as $W'=W_0+BA$, where $W_0\in\mathbb{R}^{d\times k}$ remains frozen, and $A\in\mathbb{R}^{r\times k}$ and $B\in\mathbb{R}^{d\times r}$ are trainable low-rank matrices with $r\ll\min(d,k)$.

\section{Detailed Data Stream Composition}
\label{app:stream_composition}
Following the StrCVIT setting, we construct an evolving data stream, where each data chunk may contain multiple previously observed tasks samples while new tasks are progressively introduced. In our experiments, our construct three different scaling benchmarks, with 8-task, 10-task and 13-task corresponding. All these benchmarks covered a wide range of general capabilities, such as grounding, caption, classification, and VQA to domain-specific scenarios including chart understanding, OCR and remote sensing. We summarize the detailed task information in Table~\ref{tab:dataset_composition}. These three benchmarks contains 10 chunks and each data chunk sampling 1000, 2000 and 3250 samples randomly from diverse tasks datasets with different compositions, which may both from previous observed tasks and newly emerging datasets. For the inference, we use 500 samples from each tasks to evaluate the model performance of each task. Furthermore, we independently construct two additional 8-task benchmarks with 15 and 20 data chunks, respectively, each containing 1,000 training samples per chunk.

\begin{figure}[p]
    \centering
    \includegraphics[width=\linewidth]{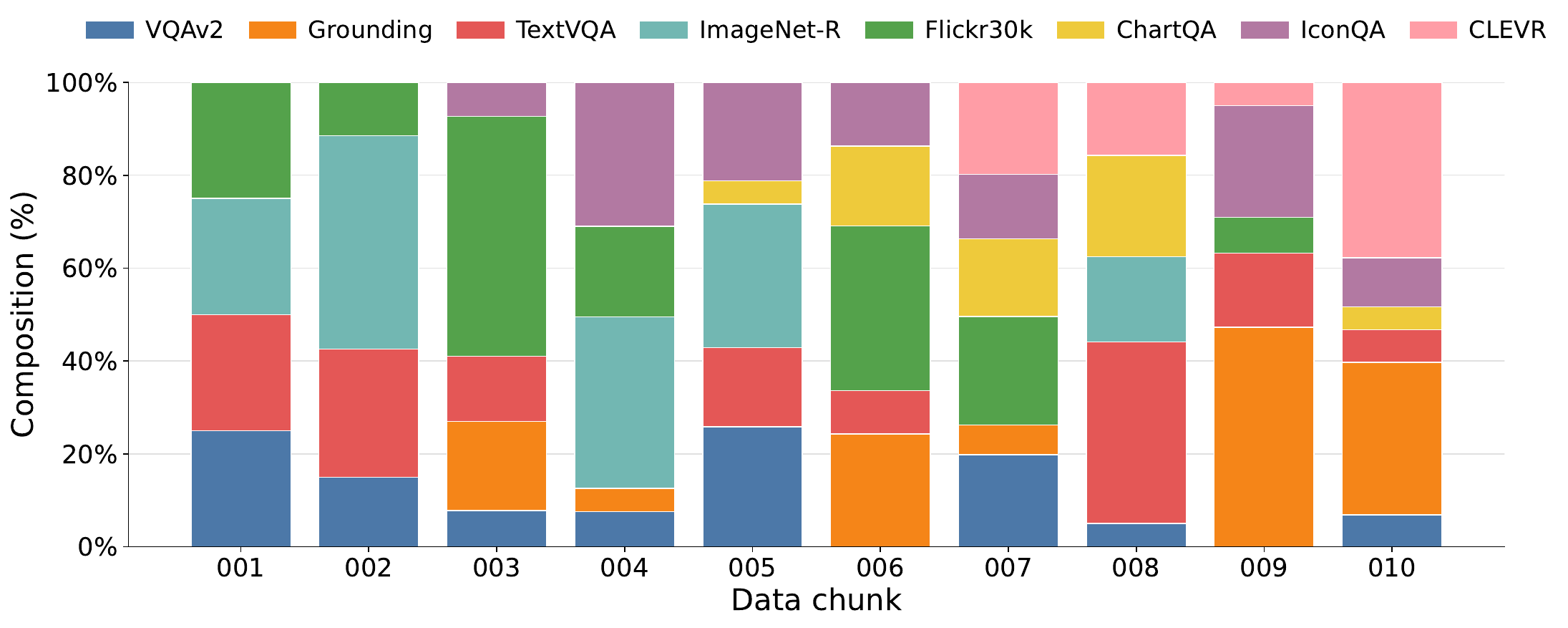}
    \caption{Composition of 10 streaming data chunks on 8 tasks.}
    \label{fig:8_composition}
\end{figure}

\begin{figure}[p]
    \centering
    \includegraphics[width=\linewidth]{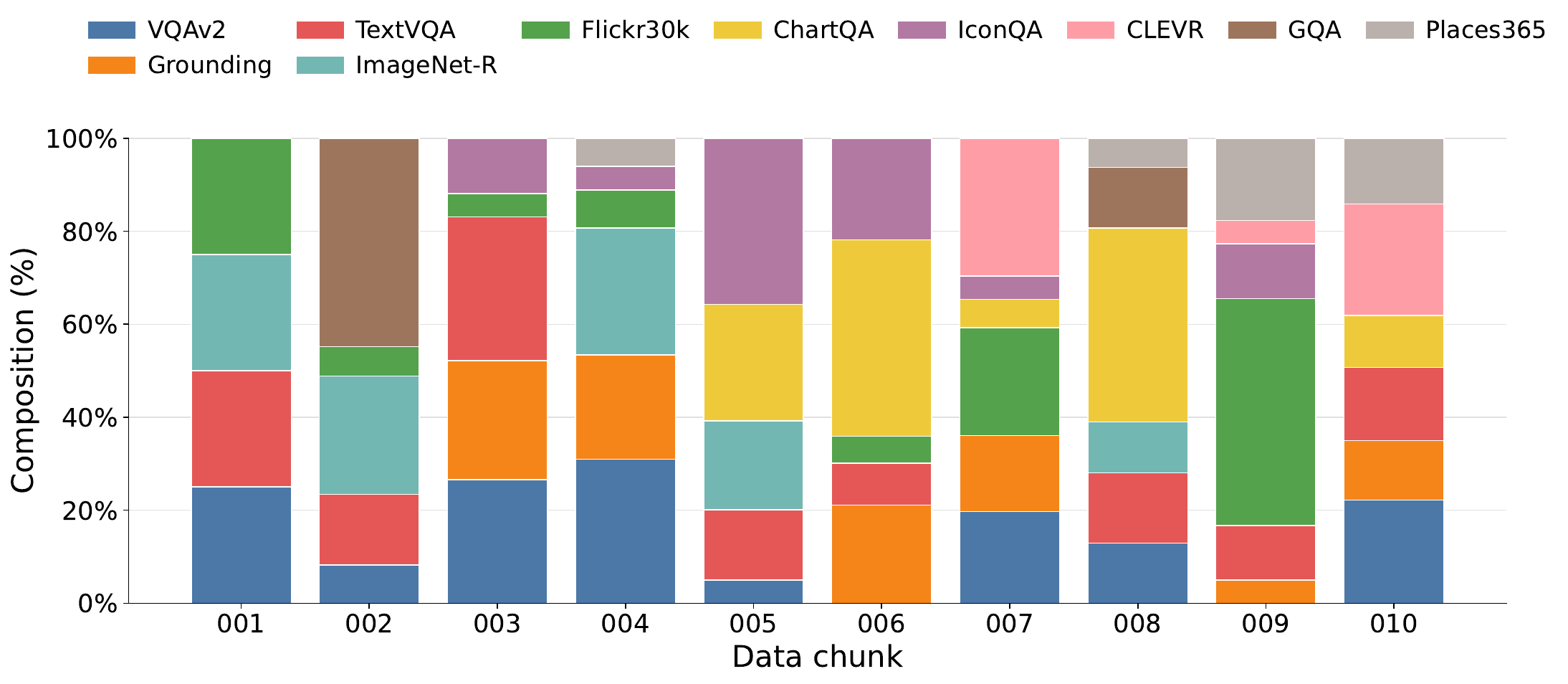}
    \caption{Composition of 10 streaming data chunks on 10 tasks.}
    \label{fig:10_composition}
\end{figure}

\begin{figure}[p]
    \centering
    \includegraphics[width=\linewidth]{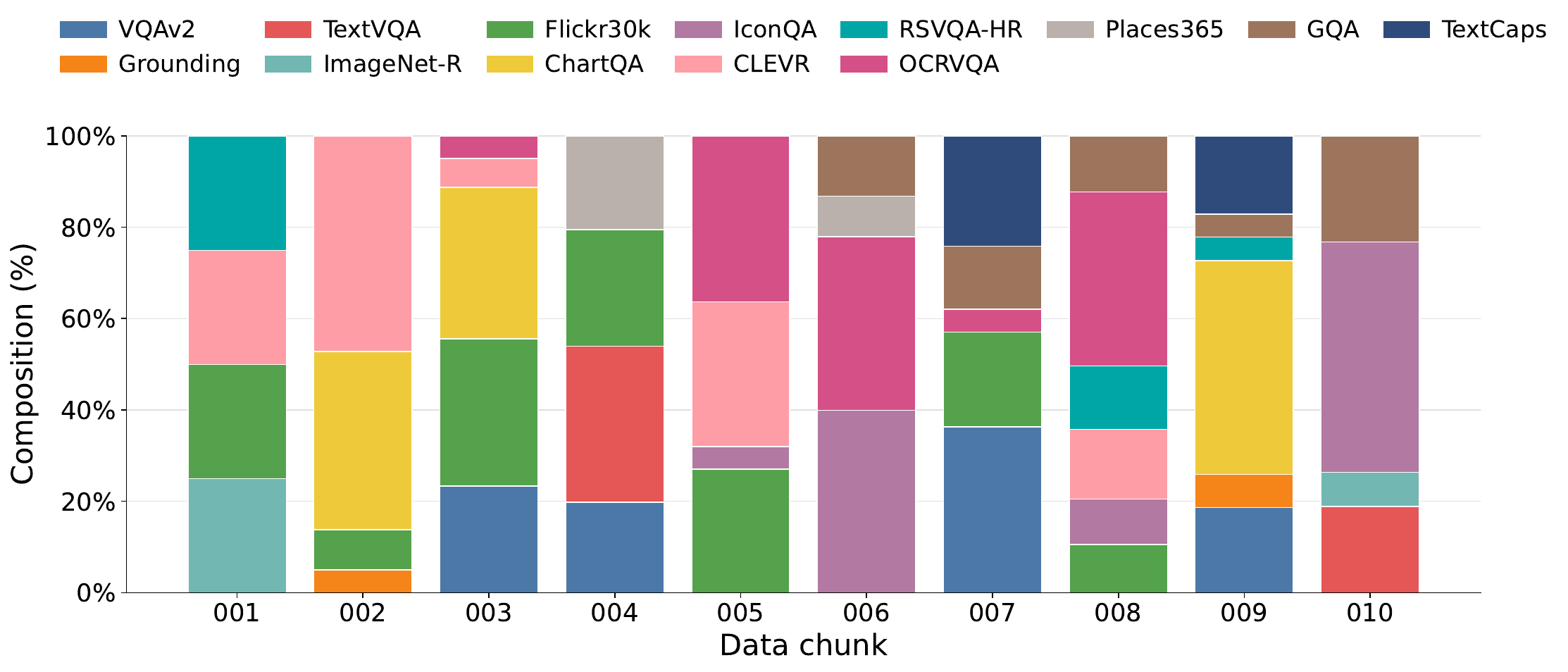}
    \caption{Composition of 10 streaming data chunks on 13 tasks.}
    \label{fig:13_composition}
\end{figure}

\begin{figure}[p]
    \centering
    \includegraphics[width=\linewidth]{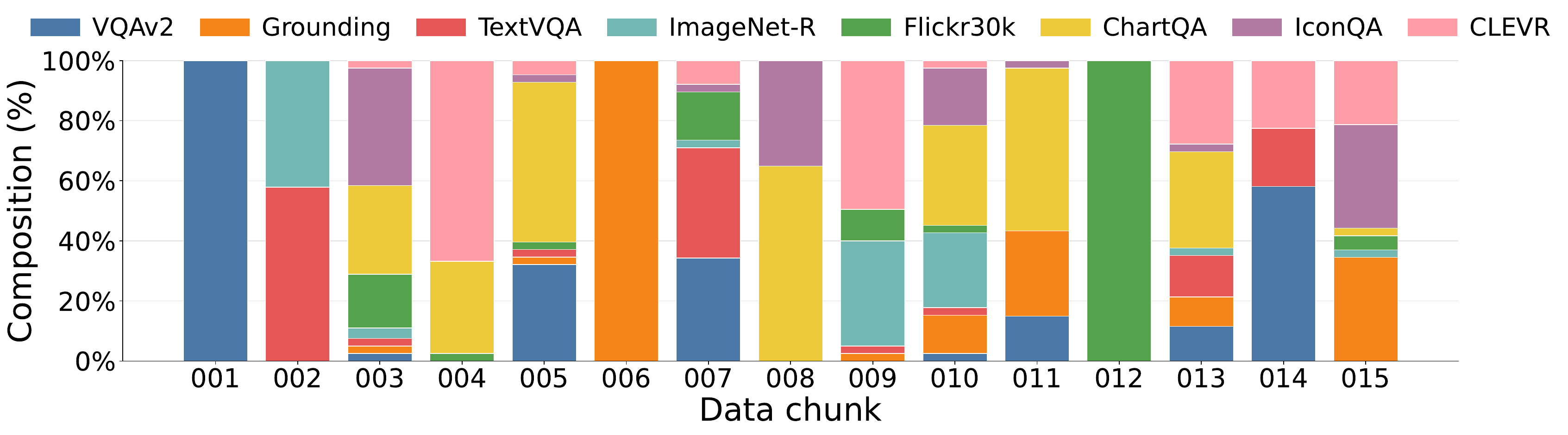}
    \caption{Composition of 15 streaming data chunks on 8 tasks.}
    \label{fig:15_chunk}
\end{figure}

\begin{figure}[p]
    \centering
    \includegraphics[width=\linewidth]{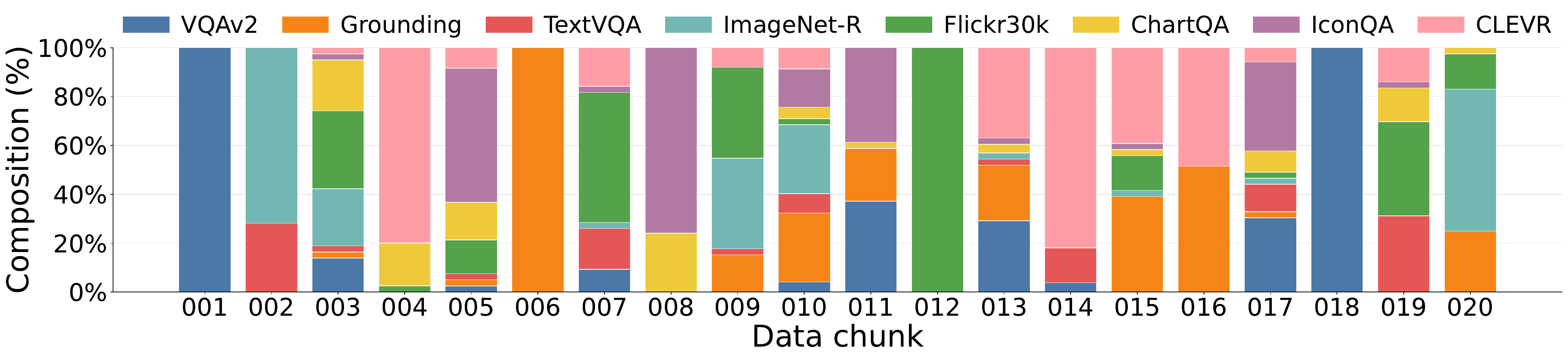}
    \caption{Composition of 20 streaming data chunks on 8 tasks.}
    \label{fig:20_chunk}
\end{figure}

Figures~\ref{fig:8_composition}--\ref{fig:20_chunk} present the detailed chunk-wise composition of the five data streams used in our experiments. Each bar corresponds to one incoming data chunk, while different colors indicate samples originating from different tasks. The height of each colored segment denotes the proportion of the corresponding task within that chunk. Across the five benchmarks, the task composition varies continuously over time, where previously observed tasks may recur in later chunks, while new tasks are progressively introduced into the stream. This results in interleaved and dynamically evolving streams rather than a sequence of isolated task blocks.

In particular, as shown in Fig~\ref{fig:8_composition}, The stream initially contains four tasks, including VQAv2, TextVQA, ImageNet-R, and Flickr30k. New task distributions are subsequently introduced at several distinct stages, where Grounding and IconQA first appear in chunk 003, ChartQA in chunk 005, and CLEVR in chunk 007. Therefore, these chunks correspond to clear distribution-emergence points in the stream. Also Previously observed tasks repeatedly disappear and reappear across later chunks, and their relative proportions vary substantially over time. This structure provides a realistic non-stationary task setting for examining whether COVE can distinguish reusable knowledge from genuinely new adaptation demands.

\section{Evaluation Metrics} 
\label{app:metrics}

\textbf{Continual Learning Metrics.} Following the evaluation protocol used in StrCVIT\citep{strlora}, we evaluate continual 
learning performance from both knowledge acquisition and forgetting perspectives. Let $a_t^m$ denote the accuracy on the $m$-th dataset after the model processes the $t$-th data chunk. At $t$ time step, the forgetting on $m$-th dataset is defined as:
\begin{equation}
F_t^m = \max\left(0, \frac{\max_{1 \leq j < t} a_j^m - a_t^m}{\max_{1 \leq j < t} a_j^m}\right).
\end{equation}
We set $F_t^m=0$ when $t=1$ or when the maximum accuracy over all previous stages is zero. This metric quantifies the relative performance decline on dataset m compared with its best performance across all previous stages. To evaluate the performance of each single dataset across the whole stream, we compute Average Performance (AP) \citep{metrics} and Average Forgetting (AF):
\begin{equation}
\mathrm{AP}_t^m = \frac{1}{t}\sum_{j=1}^{t} a_j^m,
\qquad
\mathrm{AF}_t^m = \frac{1}{t}\sum_{j=1}^{t} F_j^m.
\end{equation}
As for the overall performance across all datasets, we also report Mean Average Performance (MAP) and Mean Average Forgetting (MAF):
\begin{equation}
\mathrm{MAP}_t = \frac{1}{M}\sum_{m=1}^{M}\mathrm{AP}_t^m,
\qquad
\mathrm{MAF}_t = \frac{1}{M}\sum_{m=1}^{M}\mathrm{AF}_t^m.
\end{equation}
Higher AP and MAP indicate better overall continual performance, while lower AF and MAF indicate less catastrophic forgetting. In addition, we report Final AP, defined as the mean task accuracy after processing the final data chunk, to measure the model's final state performance.

\begin{table*}[t]
\centering
\caption{Dataset composition for different tasks.}
\label{tab:dataset_composition}

\renewcommand{\arraystretch}{1.25}
\setlength{\tabcolsep}{20pt}

\begin{tabular}{ccc}
\toprule
\textbf{Task}
& \textbf{Train Dataset}
& \textbf{Test Dataset} \\
\midrule

Grounding & RefCOCO & RefCOCO\\ \hdashline
Image Captioning & TextCaps & TextCaps \\ \hdashline
Image Classification & ImageNet-R & ImageNet-R \\ \hdashline
Scene Classification & Places365 & Places365 \\ \hdashline
Visual Question Answering (VQA) & VQAv2 & VQAv2 \\ \hdashline
Visual Reasoning VQA & GQA & GQA \\ \hdashline
Remote Sensing VQA & RSVQA-HR & RSVQA-HR\\ \hdashline
OCR VQA & OCRVQA & OCRVQA \\ \hdashline
Chart VQA & ChartQA &ChartQA \\ \hdashline
Text VQA & TextVQA & TextVQA\\ \hdashline
Image Captioning & Flickr30k & Flickr30k\\ \hdashline
Icon VQA & IconQA & IconQA \\ \hdashline
Visual Reasoning VQA & CLEVR & CLEVR \\

\bottomrule
\end{tabular}

\end{table*}

\begin{table}[t]
\centering
\small
\setlength{\tabcolsep}{8pt}
\renewcommand{\arraystretch}{1.12}
\caption{Task-specific evaluation metrics.}
\label{tab:task_metrics}
\begin{tabular}{lc}
\hline
Task & Evaluation Metric \\
\hline
Flickr30k & CIDEr \\
TextCaps & CIDEr \\
Grounding & Acc@IoU 0.5 \\
VQAv2 & VQA Accuracy \\
TextVQA & VQA Accuracy \\
GQA & Exact-match Accuracy \\
RSVQA-HR & Exact-match Accuracy \\
OCRVQA & Exact-match Accuracy \\
CLEVR & Exact-match Accuracy \\
ChartQA & Relaxed Accuracy \\
ImageNet-R & Classification Accuracy \\
Places365 & Relaxed Classification Accuracy \\
IconQA & Exact-match Accuracy \\
\hline
\end{tabular}
\end{table}

\textbf{Task-specific Evaluation Metrics.} Since our benchmark covers heterogeneous visual instruction tasks with different output formats, we adopt task-specific evaluation metrics, as summarized in Table~\ref{tab:task_metrics}. For image captioning tasks (Flickr30k and TextCaps), we use corpus-level CIDEr scores against reference captions. For visual grounding, predictions are evaluated using Acc@IoU 0.5, where a prediction is considered correct if its IoU with the ground-truth bounding box is at least 0.5. VQAv2 and TextVQA use normalized answer matching with consensus-based scoring, while other short-answer tasks adopt normalized exact matching. For ChartQA, we allow a 5\% relative tolerance for numerical answers, and Places365 uses the relaxed label-matching criterion implemented in our evaluator.
To enable cross-task aggregation, all task-specific scores are mapped to a common 0--100 scale before computing the overall metrics. Specifically, for image captioning, we normalize CIDEr as
$S_{\mathrm{caption}}=\operatorname{clip}(10\times\mathrm{CIDEr},0,100).$
The resulting overall performance is calculated as the macro-average of normalized task-specific scores, referred to as Mean Normalized Task Score. All methods are evaluated using the same metric implementation. AP, AF, MAP, and MAF are computed using unrounded intermediate results, with rounding to two decimal places applied only for final reporting.



\section{Additional Experiments}
\label{app:additional_exp}

To further examine the robustness of COVE beyond the streaming data experimental setting, we evaluate it under different chunk scalings and streams containing a larger number of tasks.

\paragraph{Different data chunk scaling.}
We further evaluate COVE under finer stream granularities by independently constructing two additional 8-task streams with 15 and 20 data chunks, respectively. As shown in Table~\ref{tab:chunk_scaling}, COVE consistently achieves the highest MAP and substantially lower MAF across both stream
granularity and model scales. With InternVL3.5-4B, COVE obtains 63.47/0.91 and 63.70/0.77 MAP/MAF under 15 and 20 chunks, respectively. As for InternVL3.5-8B, the corresponding results are 65.74/0.77 and 65.95/0.63. These results show that COVE remains effective in more data chunk setting, suggesting that its continual adaptation does not depend on a particular stream granularity.

\paragraph{Scaling to more tasks.}
We also examine whether COVE remains effective as the number of tasks increasing. Table~\ref{tab:10task_4b} reports the results on the 10-task benchmark with InternVL3.5-4B-Pretrained. COVE achieves an overall MAP of 58.74, outperforming Sequential-LoRA, MoELoRA, and
StrLoRA, while reducing MAF to 1.54. In comparison, the competing continual adaptation methods StrLoRA\citep{strlora} raises MAF to 3.01. Meanwhile, the results shown in Table~\ref{tab:13task_4b} also show that our method achieves the highest MAP 60.8 and lower MAF 1.78 compared with other methods. Therefore, the improvement of our COVE is particularly success in forgetting, indicating that the evolving vocabulary can accommodate a larger set of task distributions while preserving previously acquired knowledge.

\paragraph{Generalization to different base models.}
We further evaluate COVE with Gemma3-4B-PT to examine whether its effectiveness generalizes beyond InternVL3.5. As shown in Table~\ref{tab:gemma_8task}, COVE achieves an overall MAP of 48.22, compared with 46.43 for StrLoRA, while substantially reducing MAF from 5.75 to 1.95. COVE also improves performance on most individual tasks. These results demonstrate that the effectiveness of COVE is
not specific to the InternVL3.5 backbone and transfers consistently to a different pretrained vision-language model.

\section{Sensitive Analysis}
\label{app:senitive_analysis}

\begin{figure*}[t]
    \centering

    \begin{subfigure}[t]{0.31\textwidth}
        \centering
        \includegraphics[width=\linewidth]{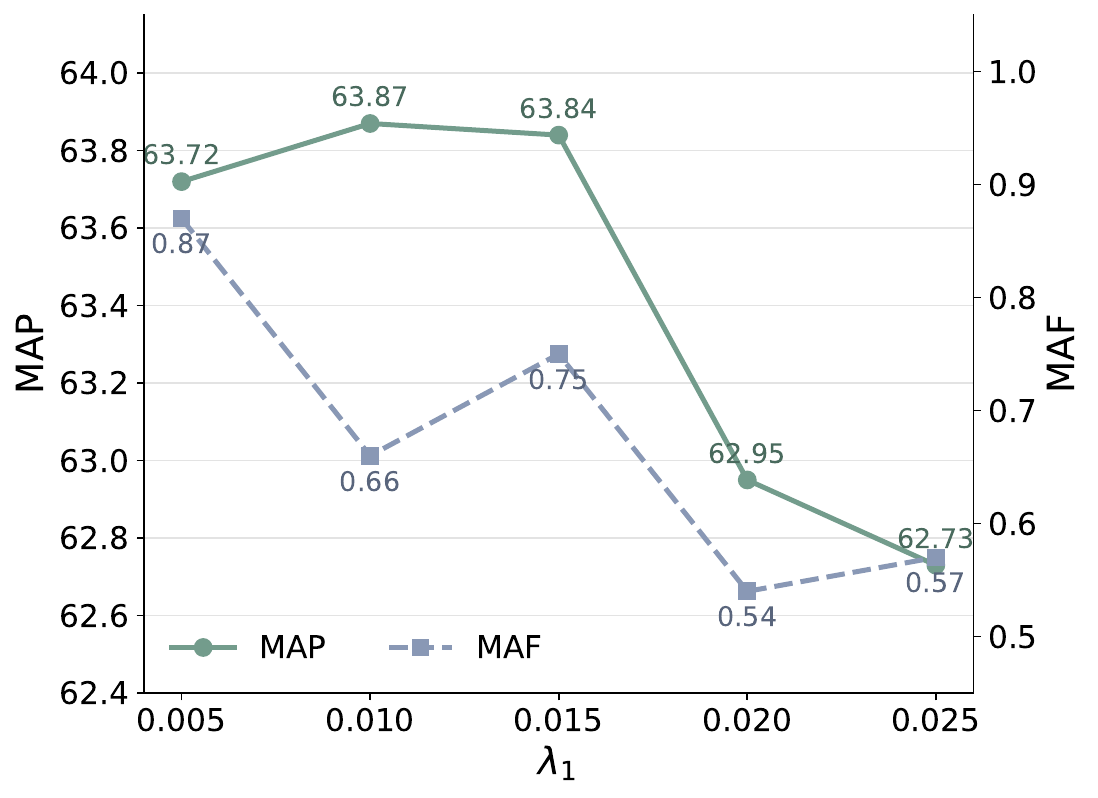}
        \caption{Sensitivity analysis of $\lambda_1$.}
        \label{fig:lambda1_sensitivity}
    \end{subfigure}
    \hfill
    \begin{subfigure}[t]{0.31\textwidth}
        \centering
        \includegraphics[width=\linewidth]{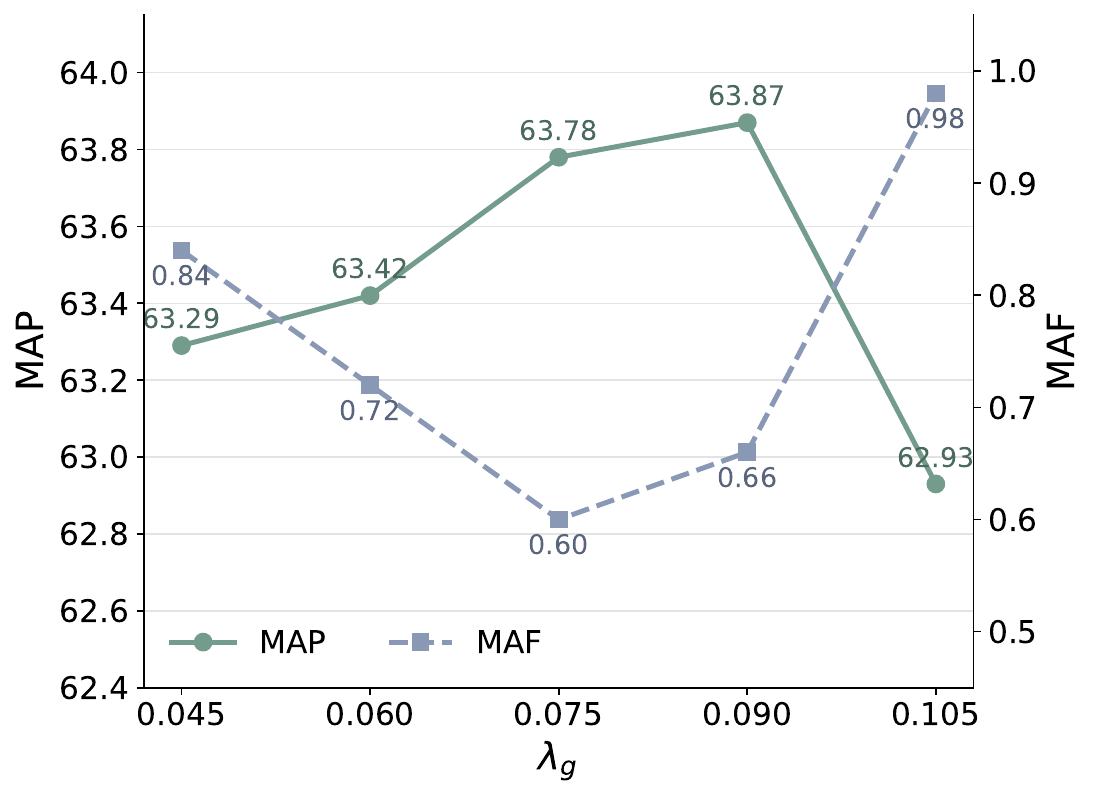}
        \caption{Sensitivity analysis of $\lambda_g$.}
        \label{fig:lambdag_sensitivity}
    \end{subfigure}
    \hfill
    \begin{subfigure}[t]{0.31\textwidth}
        \centering
        \includegraphics[width=\linewidth]{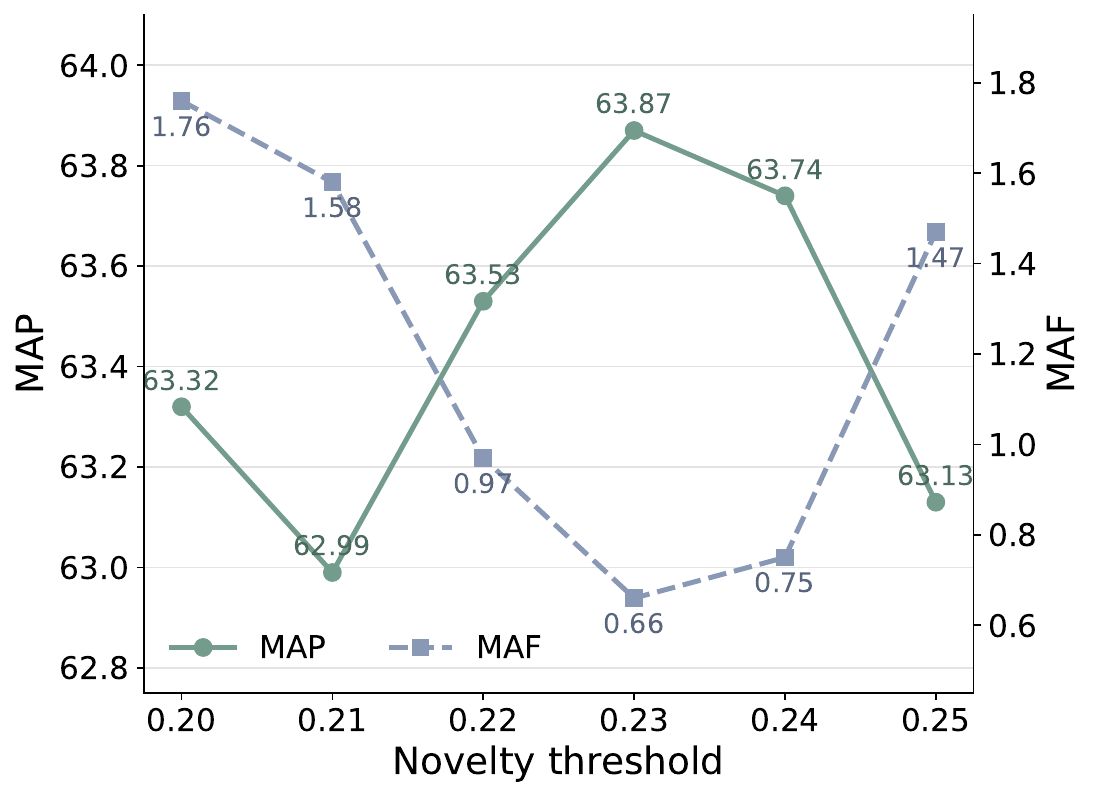}
        \caption{Sensitivity analysis of $\delta$.}
        \label{fig:novelty_threshold_sensitivity}
    \end{subfigure}

    \caption{Sensitivity analysis of $\lambda_1$, $\lambda_g$, and the novelty threshold.}
    \label{fig:hyperparameter_sensitivity}
\end{figure*}

Firstly, We investigate the sensitivity of COVE to the two hyperparameters $\lambda_1$ and $\lambda_g$, as shown in Fig.~\ref{fig:hyperparameter_sensitivity}. For $\lambda_1$, COVE maintains comparable MAP when $\lambda_1$ varies from 0.005 to 0.015, with the best MAP of 63.87 achieved at $\lambda_1=0.01$. Further increasing $\lambda_1$ leads to a noticeable drop in MAP, while MAF remains relatively low with slight fluctuations, indicating a trade-off between knowledge retention and adaptation. Meanwhile, we observe the similar trend for $\lambda_g$. The performance remains stable over a moderate range, where reaching 63.87 MAP and 0.66 MAF at $\lambda_g=0.09$, whereas an excessively large value ($\lambda_g=0.105$) degrades both metrics. As for $\delta$, which controls the criterion for identifying novel samples. As $\delta$ approaches 0.23, COVE achieves the highest MAP of 63.87 and the lowest MAF of 0.66. Deviating from this value in either direction degrades performance, indicating that an appropriate novelty threshold is important for reliably distinguishing novel samples from those that can be explained by the existing vocabulary.
Overall, COVE is robust to moderate variations in these hyperparameters, whereas extreme settings may lead to suboptimal expert refinement or inaccurate novel-sample identification, thereby affecting subsequent vocabulary expansion.

\section{Algorithm}

The complete algorithm is shown in the Algorithm~\ref{alg:cove}.

\begin{algorithm}[!ht]
\caption{Concept Vocabulary Evolution (COVE)}
\label{alg:cove}
\begin{algorithmic}[1]
\Require Data stream $\{\mathcal B_t\}_{t=1}^{T}$,
frozen pretrained model $\theta_0$, threshold $\delta$
\Ensure Evolved vocabulary $\mathcal V_T$

\For{$t=1,\ldots,T$}
    \State Extract multimodal features
    $F_t$ using $\phi_{\theta_0}$.

    \If{$t=1$}
        \State Learn the initial candidate dictionary
        $\widetilde D_1$ using Eq.~\ref{eq:init_dictionary}.
        \State Retain atoms with nonzero coefficient rows
        to obtain $D_1$.
        \State Instantiate a LoRA expert for each
        retained atom to form $\mathcal V_1$.

    \Else
        \State Compute historical sparse coefficients
        $\{c_i^{\mathrm{old}}\}$ using
        Eq.~\ref{eq:old_sparse}.

        \State Compute reconstruction residuals
        $\{r_i,e_i\}$ using Eq.~\ref{eq:residual}.

        \State Partition samples into
        $\mathcal R_t$ and $\mathcal N_t$
        using Eq.~\ref{eq:reuse_partition}.

        \State $D_t\gets D_{t-1}$

        \If{$\mathcal N_t\neq\emptyset$}
            \State Construct the candidate dictionary
            $D_t^{\mathrm{cand}}
            =[D_{t-1},\widetilde D_t]$.

            \State Learn candidate atoms using
            Eq.~\ref{eq:expansion}.

            \State Retain candidate atoms with
            nonzero coefficient rows.

            \State Expand $D_t$ with the retained atoms.
            \State Instantiate corresponding LoRA experts.
        \EndIf

        \State Form the updated vocabulary $\mathcal V_t$.
    \EndIf

    \State Compute sparse coefficients $\{c_i\}$
    over $D_t$ using Eq.~\ref{eq:new_sparse_coef}.

    \State Compose sample-specific experts using
    Eq.~\ref{eq:expert_composition}.

    \State Optimize the SFT objective
    in Eq.~\ref{eq:sft_objective}:

    \If{$t=1$}
        \State Train both LoRA matrices of all
        initialized experts.
    \Else
        \State Train newly introduced experts
        using only samples in $\mathcal N_t$.

        \State Freeze $A_j^{(\ell)}$ for
        all historical experts.

        \State Compute responsibilities $\rho_{ij}$
        using Eq.~\ref{eq:responsibility}.

        \State Refine historical experts using
        samples in $\mathcal R_t$ with
        Eq.~\ref{eq:gradient}.
    \EndIf

    \State Carry forward the adapted vocabulary $\mathcal V_t$.
\EndFor

\State \Return $\mathcal V_T$

\end{algorithmic}
\end{algorithm}

\section{Implementation Details}
\label{app:implementation_details}
\subsection{Training and Optimization Setup}

We implement COVE on InternVL3.5-4B-Pretrained and InternVL3.5-8B-Pretrained, using LoRA modules as the basic reusable adaptation units. All methods are trained under the same streaming protocol and backbone configuration for a fair comparison. For each incoming data chunk, the model is optimized only using the currently available samples, without revisiting data from the previous chunks. We use Adam with a learning rate $2\times10^{-5}$, a batch size of 32, and train for 1 epoch/ 32, 63, 102 optimizer step for each chunk. Each LoRA is set to 4 rank, with a scaling factor of 32. and LoRA modules are inserted into both the FeedForward Network layers and the self-attention layers of the LLM, while the vision encoder and the visual projection layer remain frozen throughout COVE training. 

For COVE, we initialize the dictionary from 64 candidate atoms selected via farthest-point sampling. Sparse coefficients are estimated independently for each sample using batched FISTA. We use 80 FISTA iterations within each of 20 alternating optimization rounds during dictionary construction, and 40 FISTA iterations for sample-wise coefficient estimation during training and interference. The resulting coefficients are shared across all LoRA-augmented layers within the same forward pass. Then the vocabulary refined and expanded according to the optimization described in Sec.~\ref{sec:vocabulary_con_exp}. The hyperparameter $\lambda_1$ and $\lambda_g$ controlling historical unit refinement and vocabulary expansion are set to 0.01 and 0.09, respectively, and are kept fixed across all datasets. All experiments are conducted using NVIDIA A800 GPUs, with two different random seeds, and the reported results are averaged over the two runs.

\subsection{Question-conditioned Feature Extraction}
\label{sec:feature_extraction}

We use the frozen base MLLM as the feature extractor throughout all the experiments. Rather than directly averaging all multimodal tokens, we construct a question-conditioned representation that preserves the textural semantics while emphasizing relevant visual information to corresponding question.

\paragraph{Textural Representation.}
Let $\mathbf{H}^{q}=\{\mathbf{h}^{q}_{j}\}_{j=1}^{N_q}$ denote the hidden states of the textual tokens extracted from a selected
intermediate layer of the frozen MLLM. We first apply token-wise $\ell_2$ normalization:
\begin{equation}
    \hat{\mathbf{h}}^{q}_{j}
    =
    \frac{\mathbf{h}^{q}_{j}}
    {\|\mathbf{h}^{q}_{j}\|_2}.
\end{equation}
We then average the normalized token representations and normalize the result again:
\begin{equation}
    \mathbf{z}_{q}
    =
    \operatorname{Norm}
    \left(
    \frac{1}{N_q}
    \sum_{j=1}^{N_q}
    \hat{\mathbf{h}}^{q}_{j}
    \right),
\end{equation}
where $\operatorname{Norm}(\cdot)$ denotes $\ell_2$ normalization. The resulting $\mathbf{z}_{q}$ provides a compact representation of the semantic content of the question.

\paragraph{Question-Weighted Visual Pooling.}
Let $\mathbf{H}^{v}=\{\mathbf{h}^{v}_{i}\}_{i=1}^{N_v}$ denote the visual-token hidden states from the same intermediate layer. Similarly, each visual token is first normalized as
\begin{equation}
    \hat{\mathbf{h}}^{v}_{i}
    =
    \frac{\mathbf{h}^{v}_{i}}
    {\|\mathbf{h}^{v}_{i}\|_2}.
\end{equation}
Then, we compute the relevance of each visual token to the question representation using cosine similarity:
\begin{equation}
    s_i =
    (\hat{\mathbf{h}}^{v}_{i})^{\top}\mathbf{z}_{q}.
\end{equation}
The relevance scores are converted into normalized weights using a temperature-scaled softmax:
\begin{equation}
    \alpha_i =
    \frac{\exp(s_i/\tau)}
    {\sum_{k=1}^{N_v}\exp(s_k/\tau)},
\end{equation}
where $\tau$ denotes the temperature parameter. Therefore, the question-guided visual representation is obtained as
\begin{equation}
    \mathbf{z}_{v}
    =
    \operatorname{Norm}
    \left(
    \sum_{i=1}^{N_v}
    \alpha_i \hat{\mathbf{h}}^{v}_{i}
    \right).
\end{equation}

Finally, we concatenate the textual representation and the corresponding question-weighted visual representation:
\begin{equation}
    \mathbf{f}(x,q)
    =
    \operatorname{Norm}
    \left(
    [\mathbf{z}_{q};\mathbf{z}_{v}]
    \right),
\end{equation}
where $x$ and $q$ denote the image and question, respectively. This feature is subsequently used for vocabulary construction and sample-wise routing in COVE.

\clearpage
\begin{table*}[p]
\centering
\caption{Performance comparison under different stream granularities (15 and 20 chunks). Higher AP/MAP ($\uparrow$) and lower AF/MAF ($\downarrow$) indicate better performance.}
\label{tab:chunk_scaling}
\resizebox{\textwidth}{!}{%
\begin{tabular}{lcccccccccccccccccc}
\toprule
Method & \multicolumn{2}{c}{VQAv2} & \multicolumn{2}{c}{Grounding} & \multicolumn{2}{c}{TextVQA} & \multicolumn{2}{c}{ImageNet-R} & \multicolumn{2}{c}{Flickr30k} & \multicolumn{2}{c}{ChartQA} & \multicolumn{2}{c}{IconQA} & \multicolumn{2}{c}{CLEVR} & \multicolumn{2}{c}{Overall} \\
\cmidrule(lr){2-3}\cmidrule(lr){4-5}\cmidrule(lr){6-7}\cmidrule(lr){8-9}\cmidrule(lr){10-11}\cmidrule(lr){12-13}\cmidrule(lr){14-15}\cmidrule(lr){16-17}\cmidrule(lr){18-19}
 & AP$\uparrow$ & AF$\downarrow$ & AP$\uparrow$ & AF$\downarrow$ & AP$\uparrow$ & AF$\downarrow$ & AP$\uparrow$ & AF$\downarrow$ & AP$\uparrow$ & AF$\downarrow$ & AP$\uparrow$ & AF$\downarrow$ & AP$\uparrow$ & AF$\downarrow$ & AP$\uparrow$ & AF$\downarrow$ & MAP$\uparrow$ & MAF$\downarrow$ \\
\midrule

\multicolumn{19}{l}{\textbf{InternVL3.5-4B-Pretrained, 20 chunks}} \\
\midrule
Sequential-LoRA & 69.62 & 2.48 & 59.03 & 2.75 & 73.48 & 2.09 & 34.50 & 7.70 & 6.81 & 4.85 & 83.21 & 1.30 & 64.24 & 3.90 & 76.18 & 20.60 & 58.38 & 5.71 \\
MoELoRA & 69.12 & 2.10 & 56.85 & 3.35 & 70.37 & 1.30 & 36.29 & \textbf{1.75} & 6.80 & 3.25 & 80.84 & \textbf{0.22} & 67.95 & 2.65 & 85.09 & 7.20 & 59.16 & 2.73 \\
StrLoRA & 71.23 & 0.85 & 64.09 & 0.95 & 73.95 & 0.42 & 36.66 & 7.55 & 7.14 & 6.10 & 79.32 & 0.40 & \textbf{74.66} & 0.45 & 88.33 & 5.75 & 61.92 & 2.81 \\
COVE (Ours) & \textbf{71.398} & \textbf{0.382} &
\textbf{64.355} & \textbf{0.717} & \textbf{77.072} &
\textbf{0.174} & \textbf{40.715} & 2.003 & \textbf{7.363} &
\textbf{1.298} & \textbf{83.385} & 0.813 & 74.380 &
\textbf{0.246} & \textbf{90.900} & \textbf{0.554} &
\textbf{63.696} & \textbf{0.773} \\

\midrule
\multicolumn{19}{l}{\textbf{InternVL3.5-4B-Pretrained, 15 chunks}} \\
\midrule
Sequential-LoRA & 69.27 & 2.73 & 58.18 & 3.10 & 72.28 & 2.74 & 33.50 & 8.90 & 6.71 & 5.45 & 82.66 & 1.65 & 63.44 & 4.35 & 74.63 & 23.40 & 57.58 & 6.54 \\
MoELoRA & 69.00 & 2.30 & 56.53 & 3.65 & 69.82 & 1.55 & 35.79 & 2.35 & 6.73 & 3.65 & 80.54 & \textbf{0.37} & 67.35 & 3.00 & 84.14 & 8.60 & 58.74 & 3.18 \\
StrLoRA & 71.29 & 0.95 & 63.87 & 1.20 & 73.55 & 0.54 & 36.21 & 8.00 & 7.10 & 6.75 & 79.17 & 0.49 & \textbf{74.34} & 0.65 & 87.41 & 6.85 & 61.62 & 3.18 \\
COVE (Ours) & \textbf{71.447} & \textbf{0.421} &
\textbf{64.180} & \textbf{0.836} & \textbf{76.889} &
\textbf{0.228} & \textbf{40.493} & \textbf{2.323} &
\textbf{7.324} & \textbf{1.463} & \textbf{83.207} & 0.907 &
74.133 & \textbf{0.329} & \textbf{90.087} & \textbf{0.767} & \textbf{63.470} & \textbf{0.909} \\

\midrule
\multicolumn{19}{l}{\textbf{InternVL3.5-8B-Pretrained, 20 chunks}} \\
\midrule
Sequential-LoRA & 70.45 & 2.30 & 61.25 & 3.50 & 77.15 & 2.10 & 37.05 & 7.20 & 7.22 & 5.20 & 88.10 & 1.20 & 66.30 & 4.20 & 78.80 & 19.50 & 60.79 & 5.65 \\
MoELoRA & 70.65 & 1.70 & 59.80 & 2.95 & 74.70 & 1.20 & 38.45 & \textbf{1.60} & 7.27 & 3.05 & 86.60 & \textbf{0.20} & 70.70 & 2.20 & 87.50 & 7.20 & 61.96 & 2.51 \\
StrLoRA & 72.00 & 0.70 & 65.20 & 0.85 & 77.50 & 0.35 & 39.20 & 6.60 & 7.49 & 5.70 & 85.80 & 0.30 & 77.10 & 0.35 & 91.30 & 5.00 & 64.45 & 2.48 \\
COVE (Ours) & \textbf{72.354} & \textbf{0.278} &
\textbf{65.745} & \textbf{0.652} & \textbf{80.003} &
\textbf{0.148} & \textbf{42.345} & 1.853 & \textbf{7.547} &
\textbf{1.104} & \textbf{88.295} & 0.396 & \textbf{77.595} &
\textbf{0.182} & \textbf{93.695} & \textbf{0.454} &
\textbf{65.947} & \textbf{0.633} \\

\midrule
\multicolumn{19}{l}{\textbf{InternVL3.5-8B-Pretrained, 15 chunks}} \\
\midrule
Sequential-LoRA & 70.05 & 2.55 & 60.40 & 4.00 & 75.95 & 2.60 & 36.35 & 8.30 & 7.14 & 5.65 & 87.60 & 1.60 & 65.30 & 4.90 & 77.20 & 22.60 & 60.00 & 6.53 \\
MoELoRA & 70.30 & 1.80 & 59.35 & 3.25 & 74.12 & 1.40 & 37.90 & 2.15 & 7.22 & 3.50 & 86.25 & \textbf{0.30} & 70.32 & 2.40 & 86.50 & 8.70 & 61.50 & 2.94 \\
StrLoRA & 71.96 & 0.78 & 64.90 & 1.08 & 77.00 & 0.48 & 38.76 & 7.20 & 7.46 & 6.15 & 85.55 & 0.42 & 76.82 & 0.47 & 90.55 & 5.90 & 64.13 & 2.81 \\
COVE (Ours) & \textbf{72.388} & \textbf{0.343} &
\textbf{65.573} & \textbf{0.729} & \textbf{79.804} &
\textbf{0.178} & \textbf{42.153} & \textbf{2.047} &
\textbf{7.537} & \textbf{1.297} & \textbf{88.093} & 0.534 &
\textbf{77.453} & \textbf{0.268} & \textbf{92.907} &
\textbf{0.731} & \textbf{65.739} & \textbf{0.766} \\

\bottomrule
\end{tabular}%
}
\end{table*}

\begin{table*}[p]
\centering
\caption{Performance comparison on the 10-task benchmark with InternVL3.5-4B-Pretrained. Higher AP/MAP ($\uparrow$) and lower AF/MAF ($\downarrow$) indicate better performance.}
\label{tab:10task_4b}
\resizebox{\textwidth}{!}{%
\begin{tabular}{lcccccccccccccccccccccc}
\toprule
Method
& \multicolumn{2}{c}{VQAv2}
& \multicolumn{2}{c}{Grounding}
& \multicolumn{2}{c}{TextVQA}
& \multicolumn{2}{c}{ImageNet-R}
& \multicolumn{2}{c}{Flickr30k}
& \multicolumn{2}{c}{ChartQA}
& \multicolumn{2}{c}{IconQA}
& \multicolumn{2}{c}{CLEVR}
& \multicolumn{2}{c}{GQA}
& \multicolumn{2}{c}{Places365}
& \multicolumn{2}{c}{Overall} \\

\cmidrule(lr){2-3}
\cmidrule(lr){4-5}
\cmidrule(lr){6-7}
\cmidrule(lr){8-9}
\cmidrule(lr){10-11}
\cmidrule(lr){12-13}
\cmidrule(lr){14-15}
\cmidrule(lr){16-17}
\cmidrule(lr){18-19}
\cmidrule(lr){20-21}
\cmidrule(lr){22-23}

& AP$\uparrow$ & AF$\downarrow$
& AP$\uparrow$ & AF$\downarrow$
& AP$\uparrow$ & AF$\downarrow$
& AP$\uparrow$ & AF$\downarrow$
& AP$\uparrow$ & AF$\downarrow$
& AP$\uparrow$ & AF$\downarrow$
& AP$\uparrow$ & AF$\downarrow$
& AP$\uparrow$ & AF$\downarrow$
& AP$\uparrow$ & AF$\downarrow$
& AP$\uparrow$ & AF$\downarrow$
& MAP$\uparrow$ & MAF$\downarrow$ \\

\midrule
Zero-shot
& 69.00 & --
& 52.60 & --
& 20.13 & --
& 25.80 & --
& 6.29 & --
& 53.60 & --
& 64.40 & --
& 85.80 & --
& 68.20 & --
& 9.40 & --
& 45.52 & --\\

Sequential-LoRA
& 69.10 & 1.90
& 58.80 & 2.70
& 72.40 & 1.55
& 34.80 & 7.20
& 6.85 & 4.80
& 78.10 & 1.30
& 66.90 & 3.80
& 76.20 & 17.50
& 67.90 & 2.10
& 9.10 & 15.00
& 54.02 & 5.79 \\

MoELoRA
& 69.40 & 1.40
& 60.30 & 2.50
& 72.90 & 1.10
& 36.10 & 2.70
& 6.98 & 3.40
& 79.30 & 0.70
& 69.70 & 2.40
& 83.20 & 6.50
& 69.10 & 1.20
& 9.50 & 10.20
& 55.65 & 3.21 \\

StrLoRA
& 71.13 & \textbf{0.62}
& 63.40 & \textbf{0.55}
& 73.82 & \textbf{0.19}
& 37.20 & 6.31
& \textbf{7.14} & 5.40
& 79.07 & \textbf{0.16}
& \textbf{74.51} & \textbf{0.20}
& \textbf{89.11} & 4.01
& 70.53 & 0.96
& 9.87 & 11.70
& 57.58 & 3.01 \\

COVE (Ours)
& \textbf{71.20} & 1.22
& \textbf{64.76} & 0.63
& \textbf{76.93} & 0.21
& \textbf{39.80} & \textbf{1.04}
& 6.92 & \textbf{2.75}
& \textbf{82.78} & 0.45
& 74.16 & 0.28
& 89.04 & \textbf{3.19}
& \textbf{71.18} & \textbf{0.36}
& \textbf{10.58} & \textbf{5.26}
& \textbf{58.74} & \textbf{1.54} \\

\bottomrule
\end{tabular}%
}
\end{table*}

\begin{table*}[p]
\centering
\caption{Performance comparison on the 13-task benchmark with InternVL3.5-4B-Pretrained. Higher AP/MAP ($\uparrow$) and lower AF/MAF ($\downarrow$) indicate better performance.}
\label{tab:13task_4b}

\resizebox{\textwidth}{!}{%
\begin{tabular}{lcccccccccccccc}
\toprule
Method
& \multicolumn{2}{c}{VQAv2}
& \multicolumn{2}{c}{Grounding}
& \multicolumn{2}{c}{TextVQA}
& \multicolumn{2}{c}{ImageNet-R}
& \multicolumn{2}{c}{Flickr30k}
& \multicolumn{2}{c}{ChartQA}
& \multicolumn{2}{c}{IconQA} \\

\cmidrule(lr){2-3}
\cmidrule(lr){4-5}
\cmidrule(lr){6-7}
\cmidrule(lr){8-9}
\cmidrule(lr){10-11}
\cmidrule(lr){12-13}
\cmidrule(lr){14-15}

& AP$\uparrow$ & AF$\downarrow$
& AP$\uparrow$ & AF$\downarrow$
& AP$\uparrow$ & AF$\downarrow$
& AP$\uparrow$ & AF$\downarrow$
& AP$\uparrow$ & AF$\downarrow$
& AP$\uparrow$ & AF$\downarrow$
& AP$\uparrow$ & AF$\downarrow$ \\

\midrule

Zero-shot
& 69.00 & --
& 52.60 & --
& 20.13 & --
& 25.80 & --
& 6.29 & --
& 53.60 & --
& 64.40 &  --\\

Sequential-LoRA
& 68.85 & 2.30
& 58.22 & 3.25
& 71.65 & 2.10
& 33.90 & 8.30
& 6.72 & 5.50
& 77.45 & 1.85
& 65.88 & 4.70 \\

MoELoRA
& 69.12 & 1.70
& 59.85 & 2.85
& 72.48 & 1.48
& 35.42 & 3.45
& 6.91 & 4.05
& 78.88 & 1.05
& 69.10 & 2.90 \\

StrLoRA
& 70.82 & \textbf{0.95}
& 63.75 & 0.82
& 73.62 & 0.46
& 36.55 & 7.45
& \textbf{7.06} & 6.10
& 79.12 & \textbf{0.42}
& 73.95 & 0.53 \\

COVE (Ours)
& \textbf{71.08} & 1.08
& \textbf{64.28} & \textbf{0.78}
& \textbf{76.15} & \textbf{0.38}
& \textbf{39.14} & \textbf{1.42}
& 6.88 & \textbf{3.15}
& \textbf{82.10} & 0.62
& \textbf{74.25} & \textbf{0.48} \\

\bottomrule
\end{tabular}%
}

\vspace{1mm}

\resizebox{\textwidth}{!}{%
\begin{tabular}{lcccccccccccccc}
\toprule
Method
& \multicolumn{2}{c}{CLEVR}
& \multicolumn{2}{c}{GQA}
& \multicolumn{2}{c}{Places365}
& \multicolumn{2}{c}{RSVQA-HR}
& \multicolumn{2}{c}{OCRVQA}
& \multicolumn{2}{c}{TextCaps}
& \multicolumn{2}{c}{Overall} \\

\cmidrule(lr){2-3}
\cmidrule(lr){4-5}
\cmidrule(lr){6-7}
\cmidrule(lr){8-9}
\cmidrule(lr){10-11}
\cmidrule(lr){12-13}
\cmidrule(lr){14-15}

& AP$\uparrow$ & AF$\downarrow$
& AP$\uparrow$ & AF$\downarrow$
& AP$\uparrow$ & AF$\downarrow$
& AP$\uparrow$ & AF$\downarrow$
& AP$\uparrow$ & AF$\downarrow$
& AP$\uparrow$ & AF$\downarrow$
& MAP$\uparrow$ & MAF$\downarrow$ \\

\midrule

Zero-shot
& 85.80 & --
& 68.20 & --
& 9.40 & --
& 48.70 & --
& 22.40 & --
& 46.10 & --
& 44.03 & -- \\

Sequential-LoRA
& 74.92 & 19.20
& 67.35 & 2.75
& 8.86 & 16.50
& 62.35 & 4.90
& 48.62 & 6.80
& 78.42 & 5.30
& 55.63 & 6.42 \\

MoELoRA
& 81.90 & 8.20
& 68.75 & 1.65
& 9.20 & 12.40
& 65.20 & 3.75
& 51.28 & 4.80
& 80.45 & 3.10
& 57.58 & 3.95 \\

StrLoRA
& 87.95 & 5.50
& 70.05 & 1.25
& 9.56 & 14.20
& 66.80 & 2.85
& 52.05 & 3.60
& 81.32 & 2.70
& 59.43 & 3.60 \\

COVE (Ours)
& \textbf{88.65} & \textbf{3.75}
& \textbf{70.92} & \textbf{0.55}
& \textbf{10.20} & \textbf{6.30}
& \textbf{68.40} & \textbf{1.60}
& \textbf{54.70} & \textbf{1.85}
& \textbf{83.65} & \textbf{1.20}
& \textbf{60.80} & \textbf{1.78} \\

\bottomrule
\end{tabular}%
}

\end{table*}

\begin{table*}[p]
\centering
\caption{Performance comparison on the 8-task benchmark with Gemma3-4B-PT. Higher AP/MAP ($\uparrow$) and lower AF/MAF ($\downarrow$) indicate better performance.}
\label{tab:gemma_8task}
\resizebox{\textwidth}{!}{%
\begin{tabular}{lcccccccccccccccccc}
\toprule
Method
& \multicolumn{2}{c}{VQAv2}
& \multicolumn{2}{c}{Grounding}
& \multicolumn{2}{c}{TextVQA}
& \multicolumn{2}{c}{ImageNet-R}
& \multicolumn{2}{c}{Flickr30k}
& \multicolumn{2}{c}{ChartQA}
& \multicolumn{2}{c}{IconQA}
& \multicolumn{2}{c}{CLEVR}
& \multicolumn{2}{c}{Overall} \\
\cmidrule(lr){2-3}
\cmidrule(lr){4-5}
\cmidrule(lr){6-7}
\cmidrule(lr){8-9}
\cmidrule(lr){10-11}
\cmidrule(lr){12-13}
\cmidrule(lr){14-15}
\cmidrule(lr){16-17}
\cmidrule(lr){18-19}
& AP$\uparrow$ & AF$\downarrow$
& AP$\uparrow$ & AF$\downarrow$
& AP$\uparrow$ & AF$\downarrow$
& AP$\uparrow$ & AF$\downarrow$
& AP$\uparrow$ & AF$\downarrow$
& AP$\uparrow$ & AF$\downarrow$
& AP$\uparrow$ & AF$\downarrow$
& AP$\uparrow$ & AF$\downarrow$
& MAP$\uparrow$ & MAF$\downarrow$ \\
\midrule

\multicolumn{19}{l}{\textbf{Gemma3-4B-PT}} \\
\midrule

Zero-shot
& 14.70 & --
& 0.00 & --
& 5.80 & --
& 15.20 & --
& 0.90 & --
& 23.50 & --
& 28.00 & --
& 38.80 & --
& 15.86 & -- \\

StrLoRA
& 55.00 & 6.10
& 6.20 & 13.20
& 58.30 & 3.42
& 34.10 & 7.18
& 7.10 & 5.98
& 69.80 & 2.65
& 64.50 & 3.15
& 76.40 & 4.35
& 46.43 & 5.75 \\

COVE (Ours)
& 57.30 & 1.15
& 7.55 & 5.60
& 61.20 & 0.55
& 36.90 & 2.05
& 6.95 & 1.40
& 72.40 & 2.92
& 64.35 & 0.65
& 79.10 & 1.30
& 48.22 & 1.95 \\

\bottomrule
\end{tabular}%
}
\end{table*}


\subsection{Implementation of Expert Adaptation}

We provide further implementation details for the expert adaptation strategy introduced in Sec.~\ref{sec:adaptation}. The sparse coefficients determine the contributions of experts in the forward computation, while the reuse and novel sample assignments determine their parameter updates during backpropagation.

For each incoming sample $i$, the contribution of expert $j$ at layer $\ell$ is
\begin{equation}
    \Delta y_{ij}^{(\ell)}
    =
    s\,c_{ij}
    B_j^{(\ell)}
    A_j^{(\ell)}
    x_i^{(\ell)},
\end{equation}

where $c_{ij}$ is the sparse coefficient defined in the main text. We control expert adaptation directly at the parameter level by selectively scaling or blocking the gradients of LoRA parameters, which will not modify the expert contribution in the forward computation and the gradient propagation through the expert input.

\paragraph{Historical experts.}
For each historical expert $j\leq K_{t-1}$, we keep $A_j^{(\ell)}$ fixed and only allow $B_j^{(\ell)}$ to be refined.

For a reuse sample $i\in\mathcal{R}_t$, the gradient of $B_j^{(\ell)}$ is scaled according to its responsibility $\rho_{ij}$, while $A_j^{(\ell)}$ remains frozen:

\begin{equation}
\begin{aligned}
    \nabla_{A_j^{(\ell)}}\mathcal{L}_i &= 0,\\
    \nabla_{B_j^{(\ell)}}\mathcal{L}_i
    &= \rho_{ij}
    \nabla_{B_j^{(\ell)}}\mathcal{L}_i^{\mathrm{std}}.
\end{aligned}
\end{equation}

For a novel sample $i\in\mathcal{N}_t$, historical experts receive no parameter updates:

\begin{equation}
    \nabla_{A_j^{(\ell)}}\mathcal{L}_i=0,
    \qquad
    \nabla_{B_j^{(\ell)}}\mathcal{L}_i=0.
\end{equation}

Historical experts therefore remain available in the forward computation for novel samples without having their parameters updated by them.

\paragraph{Newly introduced experts.}
For each newly introduced expert $j>K_{t-1}$, both $A_j^{(\ell)}$ and $B_j^{(\ell)}$ are trainable.

For a novel sample $i\in\mathcal{N}_t$, both LoRA matrices receive their standard gradients:

\begin{equation}
\begin{aligned}
    \nabla_{A_j^{(\ell)}}\mathcal{L}_i
    &= \nabla_{A_j^{(\ell)}}\mathcal{L}_i^{\mathrm{std}},\\
    \nabla_{B_j^{(\ell)}}\mathcal{L}_i
    &= \nabla_{B_j^{(\ell)}}\mathcal{L}_i^{\mathrm{std}}.
\end{aligned}
\end{equation}

In contrast, for a reuse sample $i\in\mathcal{R}_t$, newly introduced experts receive no parameter updates:

\begin{equation}
    \nabla_{A_j^{(\ell)}}\mathcal{L}_i=0,
    \qquad
    \nabla_{B_j^{(\ell)}}\mathcal{L}_i=0.
\end{equation}

\paragraph{Unified formulation.}

The above parameter-update rules can be summarized using two sample-expert coefficients:

\begin{equation}
    \eta_{ij}^{A}
    =
    \mathbb{I}[i\in\mathcal{N}_t,\,
    j>K_{t-1}],
\end{equation}
\begin{equation}
    \eta_{ij}^{B}
    =
    \mathbb{I}[i\in\mathcal{R}_t,\,
    j\leq K_{t-1}]\rho_{ij}
    +
    \mathbb{I}[i\in\mathcal{N}_t,\,
    j>K_{t-1}],
\end{equation}
where $\mathbb{I}[\cdot]$ is the indicator function. The parameter gradients are controlled as follows:
\begin{equation}
\begin{aligned}
    \nabla_{A_j^{(\ell)}}\mathcal{L}_i
    &=
    \eta_{ij}^{A}
    \nabla_{A_j^{(\ell)}}\mathcal{L}_i^{\mathrm{std}},\\
    \nabla_{B_j^{(\ell)}}\mathcal{L}_i
    &=
    \eta_{ij}^{B}
    \nabla_{B_j^{(\ell)}}\mathcal{L}_i^{\mathrm{std}}.
\end{aligned}
\label{eq:unified_expert_adaptation}
\end{equation}

These coefficients specify the sample-wise gradient updates of the LoRA parameters. Accordingly, the forward computation remains unchanged, while gradients with respect to expert inputs are propagated through standard backpropagation. This allows COVE to selectively adapt expert parameters while maintaining the gradient flow through the preceding network components.

\section{Baselines}
\label{app:baseline}
\paragraph{MoELoRA\citep{coin}.}
To mitigate catastrophic forgetting across different tasks during continual instruction tuning, MoELoRA\citep{coin} replaces a single LoRA module with a fixed set of multiple LoRA experts. Then it uses a trainable gating function to assign different weights to the experts for each input. Therefore, different incoming samples can activate different combinations of experts, which encourages expert specialization. However, MoELoRA uses fixed experts, which may limit adaptation when new patterns emerge in the data stream.

\paragraph{SMoLoRA\citep{smolora}.}
Standard MoELoRA uses a single router to select LoRA blocks based on the input. However, visual understanding and instruction requirements may change in different ways across evolving tasks, so one router may not handle both well. Therefore, SMoLoRA\citep{smolora} introduces two separate routing modules. The visual understanding (VU) router uses the average feature of the current instance to select LoRA blocks, while the instruction following (IF) router uses the embedding of the current task instruction. Then, SMoLoRA uses adaptive fusion to assign appropriate weights to the outputs of the two modules. However, SMoLoRA still relies on a predefined set of LoRA blocks. This fixed structure may not fully match the continuously changing demands of real-world data streams.

\paragraph{VariGrow\citep{varigrow}.}
\citet{varigrow} introduce VariGrow to handle continual learning without clear task boundaries or task-change information. For each incoming sample, it uses a novelty score to evaluate how familiar the sample is to existing experts. A low novelty score means that an expert is familiar with the sample, while a high score indicates that the sample is unfamiliar. Therefore, if the sample is not detected as novel, VariGrow will assign it to the existing expert with the lowest novelty score. Otherwise, it will create a new expert module to learn the new data. However, VariGrow assigns each sample to a single expert, which may be insufficient when a complex sample requires knowledge from multiple experts.

\paragraph{StrLoRA\citep{strlora}.}
In real-world streaming scenarios, each data chunk may contain different types of tasks, and their proportions can change continuously. To better adapt to such dynamic streaming data, \citet{strlora} introduce StrLoRA, a two-stage expert routing framework. By comparing textual instructions with visual features, they find that textual instructions provide a clearer signal for distinguishing task types. Therefore, StrLoRA first uses the instruction embedding to select a subset of relevant experts. Then it assigns weights to the selected experts for each visual token, allowing each token to rely on a different expert. In addition, to avoid large routing changes as the data stream evolves, StrLoRA uses a historical EMA routing reference to keep the current routing more stable. However, StrLoRA operates with a fixed expert pool, meaning that it can only select and weight existing experts rather than introduce new ones when new patterns emerge.

\end{document}